\documentclass[12pt]{article}

\usepackage{arxiv}

\usepackage[utf8]{inputenc}
\usepackage[T1]{fontenc}
\usepackage{graphicx}
\usepackage{url}
\usepackage{multirow}%
\usepackage{amsmath,amssymb,amsfonts}%
\usepackage{amsthm}%
\usepackage{mathrsfs}%
\usepackage{xcolor}%
\usepackage{booktabs}%
\usepackage{listings}
\usepackage{tcolorbox}
\usepackage{algorithm}
\usepackage{algpseudocode}
\usepackage{array,tikz}
\usepackage{threeparttable}

\newtheorem{ass}{Assumption}

\newcolumntype{L}[1]{>{\raggedright\let\newline\\\arraybackslash\hspace{0pt}}m{#1}}
\newcolumntype{C}[1]{>{\centering\let\newline\\\arraybackslash\hspace{0pt}}m{#1}}
\newcolumntype{R}[1]{>{\raggedleft\let\newline\\\arraybackslash\hspace{0pt}}m{#1}}

\newcommand{\PV}{\mathrm{PV}}
\usepackage[numbers]{natbib}
\usepackage{hyperref}

\title{From Treatment Effect Estimation to Actionable Policies: A Framework for Real-World Observational Data}

\date{}

\author{
	\href{https://orcid.org/0000-0003-1729-4124}{\includegraphics[scale=0.06]{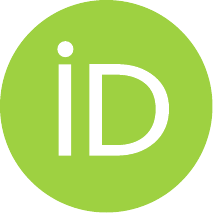}\hspace{1mm}Niki Kiriakidou}\thanks{Corresponding author}\\
	Department of Business \& Organization Administration,\\
	University of Peloponnese,\\
	Kalamata 24100, Greece.\\
	\texttt{kiriakidou@uop.gr} \\
	\And
	\href{https://orcid.org/0000-0002-3996-3301}{\includegraphics[scale=0.06]{Definitions/logo-orcid.pdf}\hspace{1mm}Ioannis E.~Livieris}\\
	Department of Business \& Organization Administration,\\
	University of Peloponnese,\\
	Kalamata 24100, Greece.\\
	\texttt{livieris@uop.gr} \\
	\And
	Theodore Kotsilieris\\
	Department of Business \& Organization Administration,\\
	University of Peloponnese,\\
	Kalamata 24100, Greece.\\
	\texttt{t.kotsilieris@go.uop.gr} \\
}

\renewcommand{\shorttitle}{From Treatment Effect Estimation to Actionable Policies}

\hypersetup{
	hidelinks,
	pdftitle={From Treatment Effect Estimation to Actionable Policies: A Framework for Real-World Observational Data},
	pdfsubject={cs.LG, stat.ML, stat.ME},
	pdfauthor={Niki Kiriakidou, Ioannis E. Livieris and Theodore Kotsilieris},
	pdfkeywords={Causal inference, treatment effect estimation, policy evaluation, observational data},
}

\begin{document}
\maketitle\vspace{-.5cm}

\begin{abstract}
Treatment effect estimation from observational data presents fundamental challenges for real-world deployment, as the absence of ground-truth counterfactuals precludes standard supervised learning evaluation and translating model predictions into actionable policies requires systematic frameworks beyond model training. In this work, we propose a decision-oriented framework for evaluating candidate treatment-effect models on real-world observational data and determining whether their induced treatment policies satisfy pre-specified criteria for cautious policy translation. The proposed framework is composed of two phases: (i) \textit{quantitative evaluation}, which enables policy-oriented model selection without ground-truth counterfactuals, and (ii) \textit{policy development}, which translates the selected model's predictions into actionable recommendations through population-level effect estimation, subgroup identification and quantitative policy impact assessment. A large language model layer enforces rule governance via structured system prompts{, constraining interpretation to pre-computed quantities and verdicts, with its fidelity audited automatically}. The proposed framework is applied to two real-world use cases{, from economic and healthcare policy as well as validated on semi-synthetic data,} demonstrating how causal inference can support evidence-based decision making as well as assess the credibility of policy-oriented conclusions. The code is available at \url{https://github.com/ioannislivieris/treatment_effect_estimation_on_observation_data}
\\ \\
*** This paper has been accepted for publication in \textit{Applied Sciences}. Cite: Kiriakidou, N., Livieris, I.E. \& Kotsilieris, T. (2026). From Treatment Effect Estimation to Actionable Policies: A Framework for Real-World Observational Data. \textit{Applied Sciences}. ***
\end{abstract}


\section{Introduction}

The increasing availability of real-world data and advances in machine learning provide new opportunities to advance treatment-effect estimation research across diverse application domains \cite{john2019assessing,yao2018representation,tsuboi2024multiple}. Treatment effect estimation aims to quantify how a treatment (also referred to as an intervention) affects an outcome of interest. In observational data, the treatment is not assigned at random and each individual is observed only under the treatment actually received \cite{yao2021survey}. The causal interpretation of an estimated association depends primarily on the choice of covariates used for adjustment, a choice that is subject-matter specific and cannot be resolved by the data alone \cite{hernan2020causal,livieris2026causal,vanderweele2019principles}.

Recent advances in machine learning introduced sophisticated approaches for treatment effect estimation, including meta-learner frameworks \cite{kunzel2019metalearners}, neural network-based models \cite{shi2019adapting,yoon2018ganite,kiriakidou2024mutual} and tree-based ensemble models \cite{kiriakidou2024c,kiriakidou2026c}. Nevertheless, their transfer to real-world observational data remains limited, since existing studies predominantly evaluate performance on semi-synthetic datasets, which artificially generate counterfactuals \cite{johansson2016learning,shalit2017estimating}. Several obstacles account for this gap, as real-world datasets provide only factual outcomes, making supervised treatment-effect error metrics inapplicable and forcing practitioners to rely on proxy metrics requiring strong untestable assumptions \cite{hill2011bayesian}, population-average summaries that do not assess heterogeneity capture \cite{athey2021policy} or dataset-level diagnostics that cannot discriminate between competing models. Even where a model can be evaluated, accurate effect estimation and useful policies remain distinct objectives, since models with different individual-level estimates may induce identical treatment decisions. A favorable estimated policy value is in turn not sufficient grounds for acting on the induced policy, since it may arise under poor overlap, residual covariate imbalance or disagreement between estimators. Beyond estimation, the derivation of population-level recommendations under effect heterogeneity, the identification of subgroups warranting targeted intervention and the quantification of the impact of a model-driven policy relative to current practice are rarely specified as an explicit, pre-specified procedure with interval-based impact assessments \cite{athey2021policy,kunzel2019metalearners}. Translating quantitative causal outputs into practitioner-facing guidance is likewise typically informal, and delegating this step to a large language model without explicit rules risks contaminating the quantitative conclusions with unconstrained narrative reasoning. Taken together, these obstacles leave practitioners without principled criteria for selecting, vetting and operationalizing causal inference models in practice.


In this research, we propose a unified causal inference framework for real-world observational data, composed of two sequential phases: (i) a \textit{quantitative evaluation phase} for model selection without ground-truth counterfactuals, and (ii) a \textit{policy development phase} for translating model predictions into actionable recommendations, each augmented by a dedicated Large Language Model (LLM) interpretive layer. The first phase excludes degenerate or poorly fitting models and ranks the rest by the estimated value of the policy each one induces; while, the second re-evaluates the selected policy on held-out data, quantifies its impact relative to current practice, and withholds recommendations when the pre-specified evidence criteria are not met. At each phase the LLM interpretive layer enforces explicit rule governance through structured system prompts, which restrict it to reproducing pre-computed quantities and verdicts rather than drawing causal conclusions of its own. The framework is illustrated on two real-world decision-making use cases, specifically examining the effect of 401(k) plan eligibility on household net financial assets and right heart catheterization effects on 30-day mortality in critically ill patients, and is validated on semi-synthetic data with known counterfactuals. The main contributions are summarized as follows:

\begin{itemize}
	\item A decision-oriented framework for selecting treatment-effect models by decision utility and for gating whether their observational-data predictions provide sufficient evidence for policy translation.
	
	\item A rule-governed LLM-assisted interpretation layer, which translates pre-computed quantitative outputs into practitioner-accessible reports. Since all causal quantities and decision flags are determined upstream, the LLM serves solely as a controlled reporting interface, and does not perform causal estimation or reasoning, nor does it alter the quantitative conclusions.
	
	\item Application of the proposed framework to two real-world decision-making use cases and a semi-synthetic validation of model selection, demonstrating its ability to distinguish between settings where the evidence supports cautious policy translation and those where data limitations preclude operational recommendations.
\end{itemize}

\clearpage

The proposed framework does not claim to identify the most accurate treatment-effect model; it identifies which candidate model induces the most favorable estimated policy and then asks whether the resulting policy evidence is sufficiently credible for cautious translation.

The remainder of this paper is organized as follows: Section~\ref{Sec:2} establishes the formal problem formulation and causal inference assumptions and reviews related work on treatment effect estimation models and their applications. Section~\ref{sec:evaluation} presents a detailed description of the proposed causal inference framework for observational data. Section~\ref{Sec:Use-cases} describes the two causal inference use cases and their corresponding causal estimand and policy framing. Section~\ref{sec:experiments} reports the experimental results and policy recommendations for both use cases, together with robustness checks, a semi-synthetic validation and an audit of the LLM layer, while Section \ref{Sec:conclusions} presents the conclusions and future research directions.

\section{Background and Related Work}\label{Sec:2}

The application of treatment effect estimation models to real-world observational data presents fundamental challenges due to confounding bias as well as the absence of ground-truth counterfactuals for validation \cite{yao2021survey}. Individual-level counterfactual outcomes are generally unobservable in observational data; however, population-level causal effects may be estimable under randomized or quasi-experimental designs, and such external evidence, where available, provides an important validation target for observational causal models. Recent advances in heterogeneous treatment effect estimation have led to the development of sophisticated meta-learning frameworks and neural network architectures, which aim to address these challenges through improved confounder control, flexible modeling of treatment effect heterogeneity and data-efficient learning strategies. In this section, we provide the problem formulation and necessary notations as well as review the most prominent models for treatment effect estimation and their recent applications across diverse real-world domains. 

\subsection{Problem Formulation and Causal Assumptions}

Let us consider a $d$-dimensional covariate space $\mathcal{X}$, an outcome domain $\mathcal{Y}$ and a joint distribution $\Pi$ on $\mathcal{X} \times \{0,1\} \times \mathcal{Y}$. Given dataset $\{(\mathbf{x}_i, t_i, y_i)\}_{i=1}^n$ where $\mathbf{x}_i \in \mathcal{X}$ represents the covariates vector, $t_i \in \{0,1\}$ denotes treatment assignment and $y_i \in \mathcal{Y}$ is the observed outcome. Throughout this work, we consider the binary treatment setting, where $t_i = 1$ and $t_i = 0$ denote assignment to the treatment and control arms, respectively. The primary goal is estimating the Conditional Average Treatment Effect (CATE) defined by
\begin{equation}\label{Eq:HTE}
	\tau(\mathbf{x}) = \mathbb{E}[Y^{(1)}-Y^{(0)}\mid X=\mathbf{x}] = \mathbb{E}[Y^{(1)}\mid X=\mathbf{x}] - \mathbb{E}[Y^{(0)}\mid X=\mathbf{x}]
\end{equation}
where $(X,T,Y) \sim \Pi$. For each sample, either the control outcome $y^{(0)}_i$ or the treated outcome $y^{(1)}_i$ is observed and characterized as the \emph{factual outcome}, while the alternative remains unobservable and is characterized as the \emph{counterfactual outcome} \cite{rubin2005causal}. Note that the observed outcome is $y_i = t_i y^{(1)}_i + (1-t_i) y^{(0)}_i$ and the individual treatment effect $\tau_i = y^{(1)}_i - y^{(0)}_i$ for the $i$-th sample cannot be directly computed since only one potential outcome is observed. Identifying $\mathbb{E}[Y^{(t)}\mid X=\mathbf{x}]$ with the observable $\mathbb{E}[Y\mid T=t,X=\mathbf{x}]$ requires Assumptions~1--3 below.

Furthermore, we denote by $\hat{\mu}_0(\mathbf{x})$ and $\hat{\mu}_1(\mathbf{x})$ the estimated potential outcomes under control and treatment conditions, respectively, produced by a causal inference model and the estimation of CATE by $\hat{\tau}(\mathbf{x}_i) = \hat{\mu}_1(\mathbf{x}_i) - \hat{\mu}_0(\mathbf{x}_i)$; this quantity is a model-based estimate of Eq.~\eqref{Eq:HTE} and is distinct from the (unobservable) individual treatment effect $\tau_i=y_i^{(1)}-y_i^{(0)}$ defined above. The propensity score $\hat{g}(\mathbf{x}_i) = P(T=1|\mathbf{x}_i)$ denotes an estimate of the probability of receiving treatment, given the sample's covariates, used to adjust for confounding through inverse propensity weighting. Finally, a treatment policy $\pi: \mathcal{X} \rightarrow \{0,1\}$ assigns treatment decisions based on unit characteristics.

Valid causal inference, under the potential outcomes framework of Rubin \cite{rubin2005causal}, requires three fundamental assumptions \cite{hernan2020causal,rubin2005causal}:

\begin{ass}[Unconfoundedness]\label{Ass:1}
	Treatment assignment is independent of potential outcomes given the observed covariates $\mathbf{x}_i$, namely 	$\{Y^{(0)}, Y^{(1)}\} \perp T \mid X$.
\end{ass}

\begin{ass}[Positivity]\label{Ass:2}
	Every individual has a non-zero probability of receiving either treatment, such that
$\eta \leq g(\mathbf{x}) \leq 1-\eta$, with $g(\mathbf{x})=P(T=1\mid X=\mathbf{x})$, for some $\eta \in (0, 0.5)$ and all $\mathbf{x} \in \mathcal{X}$.
\end{ass}

\begin{ass}[Consistency and SUTVA]\label{Ass:3}
	The observed outcome satisfies $y_i = t_i y^{(1)}_i + (1-t_i) y^{(0)}_i$, with no interference between units and no hidden treatment versions.
\end{ass}

\noindent{}We retain the potential-outcomes notation only because it provides a compact definition of the estimands (CATE, ATE, policy value) and of the estimators used below; it does not by itself make an estimate causal. The substantive content of Assumption~\ref{Ass:1} lies in the choice of the adjustment set, which is discussed in Section~\ref{sec:evaluation}.

\subsection{Treatment Effect Estimation Models}

K{\"u}nzel et al. \cite{kunzel2019metalearners} introduced meta-learning frameworks for heterogeneous treatment effect estimation, which separate confounder control from CATE estimation into two sequential steps. The S-Learner treats the treatment indicator as an additional feature and estimates a combined response surface using a single base learner, deriving treatment effects by comparing predictions under treatment versus control conditions for the same unit. In contrast, T-Learner trains separate models for treatment and control groups to estimate the potential outcomes independently. The primary advantage of these meta-learning approaches is their flexibility to utilize any supervised learning algorithm as base learner, including Random Forest (RF), $k$-Nearest Neighbors (NN), and Linear Regression (LR). However, the main drawback of S-Learner is that it usually fails to capture treatment-specific patterns when a single model cannot encode different feature smoothness for both groups. On the other hand, T-Learner's performance degrades under severe treatment group imbalance where insufficient data exists for reliable model training in the smaller group.

Shi et al. \cite{shi2019adapting} proposed Dragonnet, a neural network architecture for causal effect estimation from tabular data. The model employs a three-head design that jointly predicts potential outcomes for both treatment and control conditions alongside propensity scores, all built upon shared representation layers that learn treatment-relevant features. A key innovation is the targeted regularization technique, which leverages the sufficiency of propensity scores to improve treatment effect estimation by ensuring the learned representations capture both prognostic factors (affecting outcomes regardless of treatment) and predictive factors (moderating treatment effects). Across benchmark datasets, targeted regularization was shown to improve estimation accuracy relative to comparable neural architectures \cite{shalit2017estimating,yoon2018ganite,louizos2017causal}.

Athey et al. \cite{athey2019generalized} introduced Causal Forest model, which constructs data-adaptive weights based on the similarity between each training observation and a target point $\mathbf{x}$, in contrast to standard random forests that average predictions across individual trees. These weights are then used to estimate the Conditional Average Treatment Effect (CATE) by solving a locally weighted estimating equation. The model employs ``honest'' trees \cite{athey2019generalized}, separating the subsamples used for split selection and effect estimation and uses a splitting criterion that explicitly targets treatment effect heterogeneity. Furthermore, residualizing the outcome and treatment variables improves robustness to confounding. The main advantages of the proposed model are (i) asymptotic normality, which enables valid pointwise confidence intervals and (ii) the ability to capture nonlinear treatment effect heterogeneity without imposing a parametric functional form. However, it directly estimates treatment effects rather than potential outcomes and may produce overly smoothed estimates when heterogeneity is weak relative to noise.

Kennedy \cite{kennedy2023towards} proposed DR-Learner, a two-stage meta-learner for CATE estimation based on doubly robust pseudo-outcomes. In the first stage, the outcome regressions and the propensity score are estimated and combined into the augmented inverse propensity weighted pseudo-outcome, whose conditional expectation given the covariates equals the CATE when either nuisance model is correct. In the second stage, this pseudo-outcome is regressed on the covariates using any supervised learning algorithm, while sample splitting (cross-fitting) prevents the same observations from being used for both stages. The key theoretical result is that the error of the DR-Learner differs from that of an oracle with access to the true nuisance functions by a term depending on the product of the errors of the propensity and outcome models; therefore, it can converge at fast rates even when each nuisance model is estimated at a slower rate. Nevertheless, since the pseudo-outcome involves inverse propensity weights, the DR-Learner may become unstable under limited overlap.

Kiriakidou et al. \cite{kiriakidou2024c} proposed C-XGBoost, a tree-based ensemble model for treatment effect estimation that exploits XGBoost's multi-output tree capability. The key motivation was to combine the superiority of tree-based models for handling tabular data with the representational learning advantages of neural network-based causal inference methods, learning shared representations across the potential-outcome prediction tasks. Recently, the authors \cite{kiriakidou2026c} introduced an enhanced version of the proposed model, which was also able to estimate the propensity score and incorporated a targeted regularization procedure. Comprehensive experimental evaluation on semi-synthetic benchmark collections demonstrated that both C-XGBoost and C-XGBoost (treg) achieved competitive or superior performance compared to established tree-based methods and neural network-based approaches with statistical significance confirmed through non-parametric tests and performance profile analysis.

\subsection{Application to Observational Data}

The literature on treatment effect estimation from observational data is relatively extensive (see \cite{yao2021survey} and the references therein). Next, we focus on works which (i) apply the presented model families, namely meta-learners, Dragonnet-type neural architectures and tree ensembles, to real rather than semi-synthetic observational data, or (ii) address model evaluation and selection without counterfactual ground truth.
	
Smith et al.~\cite{smith2023treatment} evaluated meta-learners \cite{kunzel2019metalearners} through simulation studies on synthetic educational data to assess their performance under confounding and non-linearity. The utilized dataset contained 1000 records composed by student and course characteristics. The comparison of X-Learner variants against traditional regression across scenarios with varying treatment effect magnitudes revealed that simple regression consistently outperformed all X-Learner approaches. Notably, the introduction of non-linearity significantly degraded X-Learner accuracy, suggesting that meta-learner methods offer limited practical benefits for heterogeneous treatment effect estimation in educational applications.

Lolak et al.~\cite{lolak2025application} applied Dragonnet with conformal inference to estimate individualized treatment effects for stroke prevention in a large retrospective cohort. In their research, they included a real-world dataset composed by 9659 stroke patients and 265588 non-stroke patients from Ramathibodi Hospital in Thailand. Using multiple causal metrics to validate consistency, the authors identified atrial fibrillation, hypertension and diabetes as significant stroke risk factors. In addition, individual treatment effect analysis identified diabetic patients not receiving antiplatelet therapy as likely beneficiaries of intervention, demonstrating the utility of personalized medicine in clinical practice.

Huang et al.~\cite{huang2025individualized} proposed Transfer-Dragonnet (TDN) and Adaptive Transfer-Dragonnet (ATDN) frameworks to address covariate distribution shifts when learning individualized treatment rules. TDN corrects covariate distribution differences by estimating participation probabilities and incorporating them into a weighted learning framework, while ATDN directly learns transfer weights without requiring imputation models; thereby, avoiding potential bias from misspecified imputation procedures. Both models were evaluated on the STAR education dataset using 400 first-grade students as the experimental sample and 5938 third-grade students as the target population. Experiments revealed that ATDN demonstrated superior practical utility by deriving more suitable individualized treatment rules for the target population. To enhance generalization ability, the authors employed targeted regularization \cite{shi2019adapting} to enforce covariate balance between real-world and experimental data.

Wendling et al.~\cite{wendling2018comparing} compared several off-the-shelf heterogeneous treatment effect estimators, in settings typical of health care database studies, where outcomes are often binary and rare. In their research, the authors proposed a simulation design in which the real covariates and treatment assignments of four observational studies are retained and only the outcomes are simulated, based on nonparametric models of the real outcomes. The reported numerical experiments revealed that Bayesian additive regression trees (BART) and causal boosting exhibited the best performance, whereas the relative performance of the remaining methods varied across studies, which motivates data-driven model selection on each new dataset.

Athey and Wager~\cite{athey2019estimating} applied causal forests to a dataset derived from the National Study of Learning Mindsets, composed of 10391 students from 76 schools, which was shared with several research teams in a workshop of the 2018 Atlantic Causal Inference Conference. The authors proposed a new methodology and showed how causal forests use estimated propensity scores to become more robust to confounding and how they can handle clustered data. In addition, they evaluated the detected heterogeneity through doubly robust scores and calibration tests.

Model selection for CATE without counterfactuals has been studied through plug-in and pseudo-outcome risks \cite{schuler2018comparison,nie2021quasi}, influence-function validation \cite{alaa2019validating}, counterfactual cross-validation \cite{saito2020counterfactual} and large-scale empirical comparisons \cite{curth2023search,mahajan2024empirical}. These works target CATE accuracy and stop at selection; none assesses whether the selected model's induced policy is credible enough to act upon or translates it into practitioner-facing guidance. Closest in spirit are high-confidence off-policy evaluation and safe policy improvement \cite{thomas2015high}, which deploy a learned policy only when a lower confidence bound on its value exceeds that of the current policy.

\section{Proposed Evaluation and Policy Development Framework}\label{sec:evaluation}

In this section, we present the proposed framework for assessing treatment effect estimation models on real-world observational data, extracting actionable policy recommendations and generating contextualized interpretive reports. At this point, we recall that the proposed framework operates in two sequential phases: \textit{quantitative evaluation} and \textit{policy development}, each augmented by a dedicated LLM interpretive layer, which transforms structured numerical outputs into natural language reports accessible to practitioners. 
%
%
Throughout, we denote 
$$e_i(\pi) = \hat{g}(\mathbf{x}_i)^{\pi(\mathbf{x}_i)}
\bigl(1-\hat{g}(\mathbf{x}_i)\bigr)^{1-\pi(\mathbf{x}_i)}
$$ 
for the estimated probability that unit $i$ receives the arm prescribed by policy $\pi$, and
\begin{equation}\label{Eq:aipw_score}
	\hat{\psi}_i = \hat{\mu}_1(\mathbf{x}_i) - \hat{\mu}_0(\mathbf{x}_i)
	+ \frac{t_i}{\hat{g}(\mathbf{x}_i)}\bigl(y_i - \hat{\mu}_1(\mathbf{x}_i)\bigr)
	- \frac{1-t_i}{1-\hat{g}(\mathbf{x}_i)}\bigl(y_i - \hat{\mu}_0(\mathbf{x}_i)\bigr)
\end{equation}
for the augmented inverse propensity weighted (AIPW) pseudo-outcome of unit $i$ \cite{chernozhukov2018double}. Since the sign of $\tau(\mathbf{x})$ depends on the direction of benefit, we define the treatment-benefit score as
\begin{equation}\label{Eq:benefit}
	b(\mathbf{x}) = d_Y\,\tau(\mathbf{x}),
	\qquad
	d_Y =
	\begin{cases}
		+1, & \text{if larger }Y\text{ is beneficial},\\
		-1, & \text{if larger }Y\text{ is adverse}.
	\end{cases}
\end{equation}
Hence, $b(\mathbf{x})>0$ denotes expected treatment benefit, and the corresponding model-induced policy is defined by
\begin{equation}\label{Eq:policy}
	\hat{\pi}_M(\mathbf{x})
	=
	\mathbb{I}\{\hat{b}(\mathbf{x})>0\},
\end{equation}
where $\mathbb{I}(\cdot)$ is the indicator function, under a zero-cost binary treatment decision. Throughout, \textit{policy} refers to $\hat\pi$, while \textit{rule} is reserved for pre-specified procedural rules (exclusion, estimand and reporting rules), and $\mathcal{A}$ is referred to only as the actionability gate.

Finally, the proposed framework uses three disjoint data partitions: \(\mathcal{D}_{\mathrm{tr}}\) for model training, \(\mathcal{D}_{\mathrm{ev}}\) for all Phase~1 evaluation and model selection, and \(\mathcal{D}_{\mathrm{po}}\) for all Phase~2 policy analyses. The selected model \(M^*\) is carried forward to \(\mathcal{D}_{\mathrm{po}}\) without re-fitting, while all quantities reported for each phase are computed on its corresponding partition. Subgroup thresholds are determined on \(\mathcal{D}_{\mathrm{ev}}\) and then applied unchanged to \(\mathcal{D}_{\mathrm{po}}\).
Furthermore, the adjustment set $\mathbf{x}$ is an input fixed by subject-matter knowledge before any model is fitted, and none of the criteria below can validate it. Under-adjustment (omitting a common cause of treatment and outcome) leaves bias that no estimator removes, whereas over-adjustment (conditioning on mediators, colliders or other post-treatment variables) can introduce bias. Adjusting for pure predictors of treatment (instruments) can also inflate variance and amplify residual bias \cite{vanderweele2019principles,cinelli2024crash}. Hence, statistical significance is not a criterion for inclusion: a post-treatment variable may be highly predictive of the outcome and still bias the estimate. We follow the disjunctive cause criterion \cite{vanderweele2019principles}, adjusting for pre-treatment covariates that cause the treatment, the outcome or both, excluding known instruments.

\subsection{Phase 1: Quantitative Evaluation and Model Selection}\label{sec:evaluation_metrics}

The quantitative evaluation phase employs a strict hierarchy: a \textit{necessary filter}, which excludes prior to ranking any model whose induced policy is \emph{degenerate}; 
a \textit{primary selection criterion}, which ranks the survivors by decision-making utility; a \textit{secondary criterion}, which assesses the quality of the ranking each model induces over units; and a \textit{set of post-hoc diagnostics}, which characterize the reliability of the selected model without influencing its selection. All criteria operate exclusively on observed factual data without requiring counterfactual ground truth.

\textit{Factual Prediction Accuracy} serves as a pragmatic screening criterion, applied prior to ranking to exclude models with clearly inadequate outcome prediction, by evaluating each model's ability to predict observed outcomes through root mean squared error (RMSE) computed separately for each treatment group:
\begin{equation}
	\text{RMSE}_{t} = \sqrt{\frac{1}{n_t} \sum_{i: t_i=t} (y_i - \hat{\mu}_t(\mathbf{x}_i))^2}, \quad t \in \{0,1\}
	\label{Eq:rmse_factual}
\end{equation}
where $n_t = \sum_{i=1}^n \mathbb{I}(t_i = t)$ is the number of units in treatment group $t$. Since RMSE is scale-dependent, we introduce a scale-free, framework-specific exclusion rule by normalizing each arm-specific RMSE by the corresponding observed outcome standard deviation $s_t$, so that $\mathrm{RMSE}(\bar y_t)=s_t$ up to the sample-standard-deviation convention. 
Along this line, a candidate model is excluded when it performs worse than this simple baseline in both treatment arms, operationalized as
\begin{equation}\label{Eq:rmse_filter}
	\frac{\text{RMSE}_0}{s_0} > \kappa
	\quad\text{and}\quad
	\frac{\text{RMSE}_1}{s_1} > \kappa.
\end{equation}
The threshold $\kappa$ is used only as a pre-specified screening heuristic and is not optimized using downstream policy outcomes. The filter is a screening criterion rather than evidence of causal validity or CATE accuracy; it is applied before model ranking and does not affect the ordering of the surviving models.


\textit{Policy Value via Inverse Propensity Weighting} \cite{athey2021policy,dudik2014doubly} serves as the primary selection criterion, measuring the expected outcome under the model-induced treatment policy derived from each model's predictions. It is preferred to prediction-accuracy criteria since it evaluates the decision utility of the policy induced by each model. Although it does not require ground-truth counterfactual outcomes, its causal interpretation still depends on the identification assumptions and on adequate estimation of the treatment-assignment mechanism \cite{athey2021policy,shalit2017estimating}. Policy value assesses the expected outcome under the treatment policy \emph{induced} by a candidate model. Hence, it is not a direct measure of CATE estimation accuracy: two models with different individual-level effect estimates may induce the same, or similarly-valued, treatment policy.

Given the estimated treatment-benefit score $\hat{b}(\mathbf{x})$ and model-induced treatment policy $\hat\pi_M(\mathbf{x})$ defined in \eqref{Eq:benefit} and \eqref{Eq:policy}, respectively, the true value of policy $\pi$, which is defined as $\PV(\pi) = \mathbb{E}[Y(\pi(X))]$ (we write $\PV$ for policy value rather than the more common $V$, to avoid confusion with variance estimators), represents the expected outcome if all units were treated according to $\pi$. Since counterfactual outcomes are unobserved, we estimate this value using a self-normalized (H\'ajek) inverse propensity weighted estimator:
\begin{equation}\label{Eq:ipw_policy_value}
	\widehat{\PV}(\pi) = \left.\sum_{i=1}^{n}
	\frac{\mathbb{I}(t_i = \pi(\mathbf{x}_i))}{e_i(\pi)}\, y_i \middle/
	\sum_{i=1}^{n} \frac{\mathbb{I}(t_i = \pi(\mathbf{x}_i))}{e_i(\pi)} \right.
\end{equation}
In this work, we selected estimator \eqref{Eq:ipw_policy_value} over the unnormalized Horvitz--Thompson estimator \cite{horvitz1952generalization} since it preserves the outcome scale and typically reduces variance under weight dispersion, at the cost of a small finite-sample bias. This trade-off is accepted since the objective is comparative policy evaluation on a common outcome scale rather than unbiased estimation of a finite-sample total. This scale comparability is particularly important for the policy contrast (Section~\ref{sec:policy_dev}), where $\widehat{\PV}(\pi)$ is compared with the observed mean outcome under current practice \cite{swaminathan2015self,hernan2020causal}. Models are ranked by $\widehat{\PV}(\pi)$, with lower values preferred for adverse outcomes and higher values for beneficial ones. To avoid selecting on in-sample noise, \eqref{Eq:ipw_policy_value} is always computed on $\mathcal{D}_{\mathrm{ev}}$, which is disjoint from $\mathcal{D}_{\mathrm{tr}}$, reducing in-sample policy-selection optimism.

\textit{Rank-Weighted Average Treatment Effect} (RATE) \cite{yadlowsky2021evaluating} serves as a secondary selection criterion, evaluating the ability of each model to rank individuals according to their estimated treatment benefit, independently of the treatment threshold. While policy value in \eqref{Eq:ipw_policy_value} assesses the utility of the specific policy defined in \eqref{Eq:policy}, RATE evaluates the quality of the underlying unit ranking. This distinction is relevant for Phase~2, where treatment-effect rankings are used to identify subgroups with differential treatment benefit.

Treating the estimated treatment-benefit score $\hat b(\cdot)=d_Y\hat\tau(\cdot)$ as the priority score, units are ordered by decreasing estimated benefit irrespective of whether $Y$ is beneficial or adverse; the targeting operator characteristic (TOC) at a prioritized fraction $u$ contrasts the average effect among the top-$u$ fraction
against the population average effect:
\begin{equation}\label{Eq:toc}
	\text{TOC}(u) =
	\mathbb{E}\!\left[Y(1)-Y(0)\mid
	F_{\hat{b}}(\hat{b}(X))\geq 1-u\right]
	-\mathbb{E}[Y(1)-Y(0)],
\end{equation}
where $F_{\hat{b}}$ denotes the distribution of the priority score. For a weight function $\alpha:(0,1]\rightarrow\mathbb{R}$, RATE is defined by
\begin{equation}
	\theta_\alpha = \int_0^1 \alpha(u)\,\text{TOC}(u)\,du,
\end{equation}
and is estimated using the sign-standardized AIPW pseudo-outcomes
$\hat\psi_i^{(b)}=d_Y\hat\psi_i$ from \eqref{Eq:aipw_score}, so
that a positive RATE denotes better treatment-benefit ranking irrespective of
the direction of the outcome, as
\begin{equation}\label{Eq:rate}
	\text{T}\widehat{\text{O}}\text{C}(u) =
	\frac{1}{\lfloor un\rfloor}
	\sum_{j=1}^{\lfloor un\rfloor}\hat{\psi}^{(b)}_{i(j)}
	-\frac{1}{n}\sum_{i=1}^{n}\hat{\psi}^{(b)}_i,
	\qquad
	\hat{\theta}_{\alpha} =
	\frac{1}{n}\sum_{j=1}^{n}
	\alpha\!\left(\frac{j}{n}\right)
	\text{T}\widehat{\text{O}}\text{C}\!\left(\frac{j}{n}\right),
\end{equation}
where $i(j)$ denotes the $j$-th individual in decreasing order of $\hat{b}$. We use a constant weight, yielding the area under the TOC curve (AUTOC), which summarizes treatment-effect prioritization across the ranking \cite{yadlowsky2021evaluating}. A value of $\theta_\alpha=0$ corresponds to no treatment-effect ranking ability, providing a natural reference for inference, while a positive value indicates that the model prioritizes units with larger treatment benefit. Notice that a confidence interval containing zero is interpreted as \emph{insufficient evidence} of treatment-effect ranking ability, not as evidence that ranking ability is absent. 

Note that models are ranked primarily by $\widehat{\PV}(\pi)$ and secondarily by $\hat{\theta}_\alpha$. Agreement between the two orderings is reported as convergent evidence and disagreement is recorded as a selection flag; nevertheless, the primary policy-value criterion $\widehat{\PV}(\pi)$ determines the final selection since it directly evaluates the deployed policy, while RATE provides complementary evidence on the reliability of the induced unit ranking.  IPW is preferred to the DR value as primary criterion since every candidate is then evaluated with the same nuisance $\hat g$, whereas the DR value \eqref{Eq:dr_policy_value} augments with the candidate's own $\hat\mu$, so candidates would not be compared on a common footing. Since overlapping marginal intervals do not quantify the uncertainty of a difference, we also report paired bootstrap differences $\widehat{\PV}(\hat\pi_{M^*})-\widehat{\PV}(\hat\pi_{M_k})$ on common resamples, and the model selected by alternative selectors (DR value, RATE, Qini \cite{yadlowsky2021evaluating} and DR $\tau$-risk \cite{schuler2018comparison}) as a sensitivity analysis. Thus, $M^*$ is the candidate favored by the pre-specified point estimate; the winner's curse, i.e., the upward bias of the maximum of noisy estimates, is the reason $M^*$ is re-evaluated on the untouched $\mathcal{D}_{\mathrm{po}}$.

\textit{Post-Selection Diagnostics.} Three complementary diagnostics assess the reliability of the selected model $M^*$. They are computed for all candidate models for transparency but do not affect model ranking. These diagnostics are deliberately excluded from ranking to avoid defining an implicit multi-objective selection rule after observing the data.

First, \textit{covariate balance} is assessed using the standardized mean difference (SMD) \cite{austin2009balance,stuart2010matching} before and after inverse propensity weighting (IPW):
\begin{equation}\label{Eq:smd}
	\mathrm{SMD}_j =
	\frac{|\bar{X}_{j,1}-\bar{X}_{j,0}|}
	{\sqrt{(s_{j,1}^2+s_{j,0}^2)/2}},
	\qquad
	\mathrm{SMD}_j^w =
	\frac{|\bar{X}_{j,1}^w-\bar{X}_{j,0}^w|}
	{\sqrt{((s_{j,1}^w)^2+(s_{j,0}^w)^2)/2}},
\end{equation}
where $\bar{X}_{j,t}$ and $s_{j,t}^2$ denote the unweighted group mean and variance, and $\bar{X}_{j,t}^w$ and $(s_{j,t}^w)^2$ their IPW-weighted counterparts. Balance is summarized by the largest weighted difference over the covariates, $\mathrm{SMD}^w_{\max}=\max_j \mathrm{SMD}^w_j$. Following common practice, an absolute SMD below a threshold $\lambda_0$ is taken as indicating negligible residual mean imbalance \cite{austin2009balance}. This threshold is heuristic rather than a formal test; values above $\lambda_0$ are flagged for further inspection rather than treated as a strict pass/fail criterion. A more permissive threshold $\lambda>\lambda_0$, which has also been used in propensity-score applications \cite{rubin2001using}, serves as the balance criterion of the gate (Section~\ref{sec:policy_dev}). Since mean balance alone does not guarantee adequate overlap, SMD is interpreted alongside inspection of propensity-score overlap.

It is worth mentioning that the balance diagnostic is not used for estimation; its role is to check the propensity model $\hat g$, which enters the primary IPW policy value \eqref{Eq:ipw_policy_value} directly and the DR estimator \eqref{Eq:dr_policy_value} through its augmentation term. Double robustness protects against misspecification of either $\hat g$ or $\hat\mu$, but not of both \cite{bang2005doubly,kang2008demystifying,seaman2018introduction}; hence, poor post-weighting balance indicates that the IPW criterion and the DR cross-check may rest on a single, possibly misspecified, nuisance model. When balance is inadequate, the natural remedy is to estimate balancing scores directly, e.g., via covariate balancing propensity scores \cite{imai2014covariate} or entropy balancing \cite{hainmueller2012entropy}.

Second, a \textit{doubly robust (DR) policy value} $\widehat{\PV}^{\mathrm{DR}}(\hat\pi_M)$ is computed as a pre-specified robustness estimator and reported alongside the primary IPW estimate $\widehat{\PV}(\hat\pi_M)$. Under Assumptions~\ref{Ass:1}--\ref{Ass:3} and standard regularity conditions \cite{hernan2020causal}, for a fixed policy the DR estimator is consistent when either $\hat{\mu}$ or $\hat g$ is consistently estimated; here $\hat\pi_M$ is learned on $\mathcal{D}_{\mathrm{tr}}$ and evaluated on disjoint data, so it is fixed conditional on $\mathcal{D}_{\mathrm{tr}}$ \cite{dudik2014doubly,bang2005doubly}:
\begin{equation}\label{Eq:dr_policy_value}
	\widehat{\PV}^{\mathrm{DR}}(\hat\pi_M) =
	\frac{1}{n}\sum_{i=1}^{n}
	\left[
	\hat{\mu}_{\hat\pi_M(\mathbf{x}_i)}(\mathbf{x}_i)
	+
	\frac{\mathbb{I}\{t_i=\hat\pi_M(\mathbf{x}_i)\}}
	{e_i(\hat\pi_M)}
	\left\{
	y_i-\hat{\mu}_{\hat\pi_M(\mathbf{x}_i)}(\mathbf{x}_i)
	\right\}
	\right].
\end{equation}
The standardized discrepancy
\begin{equation}\label{Eq:estimand_rule}
	\delta =
	\frac{\left|\widehat{\PV}(\hat\pi_M)-\widehat{\PV}^{\mathrm{DR}}(\hat\pi_M)\right|}
	{s_Y}
\end{equation}
is reported descriptively and is not used to select between estimators. $\widehat{\PV}(\hat\pi_M)$ is designated a priori as the primary estimator, while $\widehat{\PV}^{\mathrm{DR}}(\hat\pi_M)$ is used only as a pre-specified sensitivity check. Both point estimates and their confidence intervals are reported separately; no estimator is selected after observing $\delta$. A sign disagreement between the corresponding policy contrasts relative to current practice, $\widehat{\PV}(\pi)-\bar{y}$ and $\widehat{\PV}^{\mathrm{DR}}(\pi)-\bar{y}$ (Section~\ref{sec:policy_dev}), is treated as estimator-sensitive and hence does not support a directional conclusion.

Third, \textit{sensitivity to unmeasured confounding} is assessed using the E-value \cite{vanderweele2017sensitivity}, which is computed from the risk ratio $\mathrm{RR}$ of the estimated effect. For protective effects ($\mathrm{RR}<1$), the reciprocal $1/\mathrm{RR}$ is used before applying the standard E-value formula \cite{vanderweele2017sensitivity,ding2016sensitivity}:
\begin{equation}\label{Eq:evalue}
	E=\mathrm{RR}^*+
	\sqrt{\mathrm{RR}^*(\mathrm{RR}^*-1)},
	\qquad\text{with}\quad
	\mathrm{RR}^* =
	\begin{cases}
		\mathrm{RR}, & \mathrm{RR}\geq1,\\
		1/\mathrm{RR}, & \mathrm{RR}<1.
	\end{cases}	
\end{equation}
The same rule is applied to the confidence limit closest to the null; if the confidence interval includes the null, its E-value is set to $1$.

The estimated ATE is mapped to the risk-ratio scale according to outcome type \cite{vanderweele2017sensitivity,linden2020conducting}. For binary outcomes, $\widehat{\mathrm{RR}}=\hat{p}_1/\hat{p}_0$, where $\hat{p}_1$ and $\hat{p}_0$ are the estimated treatment and control risks on the same target-population scale; equivalently, $\mathrm{RR}=1+\text{A}\widehat{\text{T}}\text{E}/\hat{p}_0$. For continuous outcomes, the standardized effect $d=\text{A}\widehat{\text{T}}\text{E}/s_Y$ is mapped using $\mathrm{RR}\approx\exp(0.91d)$ as in \cite{vanderweele2017sensitivity,linden2020conducting}. Since this transformation relies on additional distributional assumptions, the resulting E-values are interpreted as approximate sensitivity measures. For ordinal outcomes, this approximation is used only when the ordinal scale is analyzed under an approximately continuous, interval-scale representation; otherwise, no E-value is reported from the standardized effect. The E-value is deliberately not a gate criterion: it has no accepted threshold, and on the continuous scale it depends on the approximation above. It is reported to the decision maker, who must judge whether an unmeasured confounder of that strength is plausible.

In the literature, alternative evaluation metrics have been proposed, including proxy-PEHE \cite{shalit2017estimating}, $\epsilon$-ATE \cite{he2022causal}, energy distance metrics and influence function diagnostics \cite{kennedy2023towards}. We exclude Proxy-PEHE since it assumes $k$-nearest neighbor matching for the missing counterfactual. We exclude $\epsilon$-ATE since it validates only the population average and cannot separate models with identical average effects but different individual predictions. Influence-function and R-loss based selectors \cite{alaa2019validating,nie2021quasi} target CATE accuracy rather than the value of the induced policy; they are complementary to, not competing with, the present criterion. 

\subsection{Phase 2: Policy Development}\label{sec:policy_dev}

After identifying the model $M^*$ inducing the highest (or lowest, for adverse outcomes) estimated policy value among the eligible candidates, Phase 2 translates its predictions into actionable recommendations. This requires quantifying population-level treatment effects, identifying subgroups with differential treatment benefit, and estimating the practical impact of model-driven policies relative to current practice. Model $M^*$ is carried forward fixed and without re-fitting, and every quantity below, including its associated diagnostics, is re-estimated on the held-out policy partition.

\textit{Average Treatment Effect Estimation} (ATE) provides evidence relevant to whether a population-level recommendation is supported under the pre-specified policy criteria, and is estimated using the AIPW estimator
\begin{equation}\label{Eq:ate_estimation}
	\text{A}\widehat{\text{T}}\text{E}
	=
	\frac{1}{n}\sum_{i=1}^{n}\hat{\psi}_i,
	\qquad
	\widehat{\mathrm{se}}
	=
	\frac{\widehat{\mathrm{sd}}(\hat{\psi}_i)}{\sqrt{n}},
\end{equation}
where $\hat{\psi}_i$ is defined in \eqref{Eq:aipw_score}. The ATE interval is the Wald interval $\text{A}\widehat{\text{T}}\text{E}\pm z_{1-\gamma/2}\,\widehat{\mathrm{se}}$, where $z_{1-\gamma/2}$ is the standard normal quantile for confidence level $1-\gamma$. Since the nuisance functions are fitted on the independent partition $\mathcal{D}_{\mathrm{tr}}$ and the AIPW score is Neyman-orthogonal, nuisance-estimation error enters only at second order \cite{chernozhukov2018double}, and	$\widehat{\mathrm{se}}$ coincides with the M-estimation sandwich variance \cite{tsiatis2006semiparametric}. A percentile bootstrap of the same scores \cite{efron1994introduction} is reported as a sensitivity check; since it holds the nuisances fixed, it does not capture propensity-estimation uncertainty, which is the source of the finite-sample advantage of bootstraps that re-estimate the propensity score \cite{austin2022bootstrap}. Policy-value contrasts, which have no simple closed form, use the bootstrap. The plug-in estimator $n^{-1}\sum_i(\hat{\mu}_1-\hat{\mu}_0)$ is reported only as a diagnostic comparator; unlike AIPW, it does not use the observed outcomes to correct outcome-model error, and resampling fixed predictions does not provide a corresponding outcome-resampling correction \cite{chernozhukov2018double}. Therefore, substantial divergence from \eqref{Eq:ate_estimation} is treated as a diagnostic of potential outcome-model misspecification. The ATE is contextualized against the control-arm mean outcome $\bar{y}_0$; under the pre-specified criterion adopted here, an ATE confidence interval containing zero is treated as insufficient evidence for population-level adoption.

\textit{Subgroup Treatment Effect Analysis.} Heterogeneity in treatment effects motivates targeted recommendations beyond the population-level ATE. High- and low-benefit subgroups are defined from
the predicted treatment-benefit score distribution as
\begin{equation}\label{Eq:subgroups}
	S_{\mathrm{high}}=\{i:\hat{b}_i>q_{75}^{(b)}\},
	\qquad
	S_{\mathrm{low}}=\{i:\hat{b}_i<q_{25}^{(b)}\},
\end{equation}
where $q_p^{(b)}$ is the $p$-th percentile of $\{\hat{b}_i\}$. Here $S_{\mathrm{high}}$ and $S_{\mathrm{low}}$ denote units with the highest and lowest predicted treatment benefit, with benefit direction standardized through $b=d_Y\tau$. For each subgroup
$S$, whether defined by benefit-score quantiles or by a practically meaningful
covariate stratum $S_{c_j}=\{i:C_i=c_j\}$, the CATE is estimated using the
same AIPW construction restricted to $S$:
\begin{equation}\label{Eq:cate}
	\widehat{\mathrm{CATE}}_S
	=
	\frac{1}{|S|}\sum_{i\in S}\hat{\psi}_i,
	\qquad
	\widehat{\mathrm{se}}_S
	=
	\frac{\widehat{\mathrm{sd}}(\hat{\psi}_i)_{i\in S}}
	{\sqrt{|S|}}.
\end{equation}
Thus, each subgroup effect is accompanied by a confidence interval. The
model-based average $|S|^{-1}\sum_{i\in S}\hat{b}_i$ is reported
separately, as it summarizes predictions rather than estimating the
subgroup's causal effect.

Since subgroup membership is determined by the ranking induced by $\hat{b}$, $\hat{\theta}_\alpha$ from \eqref{Eq:rate} is re-evaluated and used as a subgroup evidence flag: an interval covering zero indicates insufficient evidence that the model ranks units by treatment benefit, thereby weakening confidence in both subgroup effects and subgroup membership. The contrast between the high-benefit subgroup and the population is closely related to a rank-weighted average treatment effect with weight function concentrated near the subgroup quantile \cite{yadlowsky2021evaluating}, but is not identical to the integrated AUTOC statistic $\hat\theta_\alpha$ reported in Phase~1, which weights the full ranking uniformly. The two quantities are best read as complementary summaries of the same underlying treatment-effect ranking, not as equivalent estimators of a common estimand. No multiple-testing correction is applied; subgroup findings are hypothesis-generating and require prospective validation. The quantile thresholds $q_{25}^{(b)},q_{75}^{(b)}$ are fixed on $\mathcal{D}_{\mathrm{ev}}$, while the AIPW subgroup effects are estimated on the disjoint $\mathcal{D}_{\mathrm{po}}$; together with the frozen $M^*$, this reduces selection-induced optimism in the estimated subgroup effects, although uncertainty from model and threshold selection is not fully propagated. A practical-importance (magnitude) class, i.e., a minimal important difference per tail, may be configured in $\mathcal{C}$; subgroup recommendations are issued only when a subgroup interval excludes zero and such a class is configured. None was configured in either use case.

\textit{Policy Impact Assessment.} Let $\pi_{\mathrm{current}}$ denote the policy under which each unit received its observed treatment, and $\hat\pi_{M^*}(\mathbf{x})=\mathbb{I}\{\hat{b}(\mathbf{x})>0\}$ the model-induced treatment policy of the selected model under the specified zero-cost utility criterion \cite{athey2021policy}. We adopt this outcome-only policy objective as a proof of concept: treatment is recommended whenever $\hat b(\mathbf{x})>0$, ignoring treatment cost or burden. Current practice is summarized by the observed mean $\bar y=n^{-1}\sum_i y_i$, which estimates $\PV(\pi_{\mathrm{current}})$ without weighting and is used as the single reference throughout. Since the IPW value of $\hat\pi_{M^*}$ depends on $\hat g$ whereas $\bar y$ does not, the value flag $\mathcal{V}$ defined below is a screening indicator rather than a calibrated test and is always reported together with the DR contrast and its interval (Section~\ref{sec:robustness}). The treat-all and treat-none policies are evaluated with the same estimator, and $\hat\pi_{M^*}$ is compared with each of them through paired bootstrap differences. Propensity scores are clipped away from 0 and 1 in all weights, and the effective sample size $(\sum_i w_i)^2/\sum_i w_i^2$ of the policy weights is reported. The estimated retrospective policy-value contrast of $\hat\pi_M$ relative to current practice is
\begin{equation}\label{Eq:policy_improvement}
	\Delta\PV= \widehat{\PV}(\hat\pi_{M^*}) - \bar{y}.
\end{equation}
Restricting attention to a zero-cost decision is a strong simplification; a net-benefit policy follows directly: $\hat\pi_c(\mathbf{x})=\mathbb{I}\{\hat b(\mathbf{x})>c(\mathbf{x})\}$ with an explicit burden term $c(\mathbf{x})$. The corresponding DR estimate, $\widehat{\PV}^{\mathrm{DR}}(\hat\pi_{M^*})-\bar{y}$, is reported as a pre-specified sensitivity analysis, consistent with rule~\eqref{Eq:estimand_rule}; a sign disagreement between the two policy contrasts precludes a directional conclusion. The interval for $\Delta\PV$ is obtained by recomputing $\widehat{\PV}(\hat\pi_{M^*})$ and $\bar{y}$ within each bootstrap replication and taking percentiles of the resulting differences, thereby preserving their sampling covariance.

The change in the proportion of units recommended for treatment under the model-induced policy relative to the observed treatment rate is
\begin{equation}\label{Eq:treatment_rate_change}
	\Delta r_{\mathrm{treat}}
	=
	\frac{1}{n}\sum_{i=1}^{n}\hat\pi_{M^*}(\mathbf{x}_i)
	-
	\frac{1}{n}\sum_{i=1}^{n}t_i,
\end{equation}
where positive $\Delta r_{\mathrm{treat}}$ indicates that the policy recommends treatment for a larger proportion of units. The interpretation of $\Delta\PV$ as a prospective improvement assumes that observed treatment assignments reflect a stable and representative practice pattern; therefore, temporal shifts or institutional heterogeneity may make $\Delta\PV$ an upper bound rather than an operational forecast.

These criteria are combined into an \textit{actionability gate} $\mathcal{A}\in\{0,1\}$, where $\mathcal{A}=1$ requires the ATE interval to exclude zero, the IPW and DR contrasts to agree in sign, $\delta\le\delta_{\max}$, $\mathrm{SMD}^w_{\max}\le\lambda$, and adequate overlap. Since the gate certifies the reliability of the evidence rather than the desirability of the policy, a separate \textit{value flag} $\mathcal{V}=1$ records that $\Delta\PV$ favors the induced policy with an interval excluding zero. Thus $(1,1)$ supports cautious translation, $(1,0)$ a policy that passes the gate but shows no demonstrable gain, and $\mathcal{A}=0$ blocks translation. The ATE criterion requires that the treatment be shown to have an effect at all before any policy built on its effect estimates is translated; a targeted policy with null ATE (cancelling subgroup effects) is not lost, since it is still reported in the policy tables with $\mathcal{A}=0$ and its value contrast, as a candidate for confirmatory study. The gate is a conservative evidence criterion rather than a test of causal truth, and it is use-case specific, since $\mathcal{A}=1$ permits cautious policy translation but does not establish prospective benefit, and actionability additionally requires a modifiable treatment and a utility specification supplied by domain experts. When $\mathcal{A}=0$ the interpretive layer withholds recommendations and reports which criterion failed.

The outputs of Phase 2, namely $\text{A}\widehat{\text{T}}\text{E}$ and subgroup $\widehat{\mathrm{CATE}}$ estimates with confidence intervals, $\Delta\PV$, and $\Delta r_{\mathrm{treat}}$, are serialized together with the use-case context $\mathcal{C}$, which records the treatment, outcome and actionability descriptions of the application, and the diagnostics re-evaluated for $M^*$, including $\hat{\theta}_\alpha$ with its interval, covariate balance, the DR cross-check and its standardized discrepancy $\delta$ from \eqref{Eq:estimand_rule}, and the E-value. These outputs are passed to the LLM interpretive layer (Section~\ref{Sec:LLM}) for the generation of the policy report $\mathcal{R}_{\mathrm{policy}}$.

\subsection{LLM-Augmented Interpretation Layer}\label{Sec:LLM}

The LLM interpretive layer satisfies three design constraints. First, \textit{rule governance}: all decision rules, including model-selection criteria, violation thresholds, and actionability criteria, are specified explicitly in the system prompt. The LLM is thereby restricted to applying the pre-specified framework and does not derive independent causal conclusions. Second, \textit{computational closure}: the LLM receives a serialized JSON object containing only quantities computed by the pipeline and performs no arithmetic operations. All derived quantities required by the reports, including $\Delta\PV$ and its confidence interval, $\Delta r_{\mathrm{treat}}$, significance verdicts, threshold classifications, and the standardized discrepancy $\delta$ from rule \eqref{Eq:estimand_rule}, are computed upstream and provided as explicit fields. The LLM is not permitted to perform arithmetic or derive new quantities, including unit conversion or rescaling; it may only transform pre-computed outputs into natural-language statements, reproducing every value in its supplied unit, either verbatim or rounded to the digits shown. Third, \textit{epistemic transparency}: uncertainty and pre-specified limitations are reported explicitly, including treatment imbalance, estimator disagreement, extrapolation risk and violations of causal assumptions. By construction, the quantitative values and verdict fields supplied to the interpretive layer are immutable: they are computed upstream and reproduced without alteration other than rounding.

\textit{Phase 1 LLM Augmentation}: After quantitative evaluation, the model-specific metrics and pre-specified verdicts are supplied to the LLM together with the evaluation rules defined in Section~\ref{sec:evaluation_metrics}. The resulting report contains (i) a summary of the metric patterns across candidate models; (ii) identification of pre-specified methodological violations; and (iii) a rule-based justification of the selected model $M^*$ based on the computed metrics and selection-level flags.

\textit{Phase 2 LLM Augmentation}: After policy development, the policy metrics, pre-specified verdicts, and use-case context $\mathcal{C}$ are serialized into a second structured JSON object. The actionability gate $\mathcal{A}\in\{0,1\}$ is provided separately from the treatment, outcome and actionability descriptions contained in $\mathcal{C}$. The resulting report has five numbered sections: (1) the population-level effect and the value contrast with current practice; (2) the subgroup analysis, subject to the pre-specified ATE and CATE criteria; (3) the policy recommendations; (4) a redirect, issued only when $\mathcal{A}=0$, which states the failing criterion and the evidence needed instead; and (5) explicit caveats concerning data limitations, generalizability, and identified causal-assumption violations. In the recommendations, the evidence enters solely as direction and certainty, mapped from the pre-computed verdict fields, which keeps the operational reading of a result tied to the pre-specified verdicts rather than to a reader's interpretation of an effect size. Both $\mathcal{A}$ and $\mathcal{V}$ are serialized: $\mathcal{A}=0$ replaces Sections~1--3 of the report by the redirect (Section~4), $\mathcal{V}$ fixes the certainty wording of each recommendation, and the actionability description in $\mathcal{C}$ restricts recommendations to the modifiable lever. Since a deterministic template could render the same fields, the layer claims no added inferential value, but readable reporting under auditable constraints. Each report is validated automatically: every number must be traceable to the input, the recommendations must match $\mathcal{V}$ and contain no figures and the sections must match $\mathcal{A}$; otherwise, the report is regenerated.
The complete procedure is given in Algorithm~\ref{alg:llm_pipeline}.

\begin{algorithm}[!ht]
	\caption{LLM-Augmented Causal Inference Framework}
	\label{alg:llm_pipeline}
	\begin{algorithmic}[1]
		\Require Disjoint partitions $\mathcal{D}_{\mathrm{tr}},
		\mathcal{D}_{\mathrm{ev}},\mathcal{D}_{\mathrm{po}}$;
		candidate models $\mathcal{M}=\{M_1,\ldots,M_N\}$;
		context $\mathcal{C}$ containing treatment, outcome, and actionability
		descriptions; prompts $\mathcal{P}_{\mathrm{eval}},\mathcal{P}_{\mathrm{policy}}$
		\Ensure Reports $\mathcal{R}_{\mathrm{eval}},
		\mathcal{R}_{\mathrm{policy}}$; selected model $M^*$
		
		\For{each $M_k\in\mathcal{M}$}
		\State Train $M_k$ on $\mathcal{D}_{\mathrm{tr}}$
		\EndFor
		
		\Statex \textbf{--- Phase 1: Evaluation on $\mathcal{D}_{\mathrm{ev}}$ ---}
		\For{each $M_k\in\mathcal{M}$}
		\State Obtain $\hat{\tau}_{i,k}$, benefit scores
		$\hat b_{i,k}=d_Y\hat{\tau}_{i,k}$, induced policy
		$\hat\pi_{M_k}$, and $\hat{\psi}_{i,k}$ via \eqref{Eq:benefit},
		\eqref{Eq:policy}, \eqref{Eq:aipw_score}
		\State $\widehat{\PV}_k$, CI $\leftarrow$ \eqref{Eq:ipw_policy_value} \Comment{Primary criterion}
		\State $\mathrm{RMSE}_{t,k}/s_t\leftarrow$
		\eqref{Eq:rmse_factual}, \eqref{Eq:rmse_filter}  \Comment{Factual-fit filter}
		\State $\hat{\theta}_{\alpha,k}$, CI $\leftarrow$
		\eqref{Eq:rate} \Comment{Secondary criterion}
		\State $\mathrm{SMD}^{w}_k,\widehat{\PV}^{\mathrm{DR}}_k,\delta_k,E_k
		\leftarrow$
		\eqref{Eq:smd}, \eqref{Eq:dr_policy_value},
		\eqref{Eq:estimand_rule}, \eqref{Eq:evalue}
		\Comment{Diagnostics}
		\State Compute all pre-specified verdicts and threshold
		classifications
		\EndFor
		
		\State $\hat\pi_{M_k}$ is \emph{degenerate} if $n^{-1}\sum_i\hat\pi_{M_k}(\mathbf{x}_i)\notin(\varepsilon_{\pi},1-\varepsilon_{\pi})$ or $\widehat{\mathrm{sd}}_i(\hat\tau_{i,k})<\varepsilon_{\tau}$
		\State $\mathcal{M}_{\mathrm{valid}}\leftarrow
		\{M_k: \hat\pi_{M_k}\text{ not degenerate}
		\text{ and } M_k \text{ does \emph{not} meet \eqref{Eq:rmse_filter}}\}$
		
		\State $M^*\leftarrow
		\operatorname*{arg\,opt}_{M_k\in\mathcal{M}_{\mathrm{valid}}}\widehat{\PV}_k$;
		$\operatorname{opt}=\arg\min$ for adverse outcomes and
		$\operatorname{opt}=\arg\max$ otherwise
		
		\State Set $\mathrm{selection\_flags}$ to record
		\textsc{indicative} selection when the top-two CIs overlap and
		\textsc{disagreement} when
		$\arg\max_k\hat{\theta}_{\alpha,k}\neq M^*$
		
		\State $\mathcal{R}_{\mathrm{eval}}\leftarrow
		\textsc{LLM}\bigl(\mathcal{P}_{\mathrm{eval}},
		\textsc{Serialize}(
		\{\mathrm{metrics}_k,\mathrm{verdicts}_k\}_{k=1}^{N},
		\mathcal{C},M^*,\mathrm{selection\_flags})\bigr)$
		\Statex
		
		\Statex \textbf{--- Phase 2: Policy Development on
			$\mathcal{D}_{\mathrm{po}}$ with $M^*$ fixed ---}
		
		\State Predict with $M^*$ on $\mathcal{D}_{\mathrm{po}}$ without
		re-fitting; obtain $\hat{\tau}_i,\hat b_i,\hat\pi_{M^*},\hat{\psi}_i$
		
		\State $\text{A}\widehat{\text{T}}\text{E}$, CI $\leftarrow$
		\eqref{Eq:ate_estimation}
		
		\State $q_{25}^{(b)},q_{75}^{(b)}\leftarrow$ empirical quantiles of the benefit scores $\{\hat b_{i}\}$ fixed on $\mathcal{D}_{\mathrm{ev}}$ using $M^*$
		\State $S_{\mathrm{high}},S_{\mathrm{low}}\leftarrow$
		\eqref{Eq:subgroups} applied on $\mathcal{D}_{\mathrm{po}}$ using the fixed $q_{25}^{(b)},q_{75}^{(b)}$; obtain
		$\widehat{\mathrm{CATE}}_S$, CI via \eqref{Eq:cate}
		
		\State $\Delta\PV$, CI $\leftarrow$
		\eqref{Eq:policy_improvement} with joint bootstrap;
		$\Delta r_{\mathrm{treat}}\leftarrow$
		\eqref{Eq:treatment_rate_change}
		
		\State Re-evaluate $\hat{\theta}_{\alpha}$,
		$\mathrm{SMD}^{w}$, $\delta$, and $E$ on
		$\mathcal{D}_{\mathrm{po}}$ \Comment{{Gate diagnostics}}
		
		\State Compute all pre-specified significance verdicts and threshold
		classifications
		\State $(\mathcal{A},\mathcal{V})\leftarrow$ actionability gate and value flag (Section~\ref{sec:policy_dev})
		\State $\mathcal{R}_{\mathrm{policy}}\leftarrow
		\textsc{LLM}\bigl(\mathcal{P}_{\mathrm{policy}},
		\textsc{Serialize}(
		\text{A}\widehat{\text{T}}\text{E},\widehat{\mathrm{CATE}}_S,\Delta\PV,
		\Delta r_{\mathrm{treat}},\mathrm{diagnostics},\mathrm{verdicts},\mathcal{A},\mathcal{V},\mathcal{C})\bigr)$
		
		\State \Return $\mathcal{R}_{\mathrm{eval}},M^*,
		\mathcal{R}_{\mathrm{policy}}$
	\end{algorithmic}
	\vspace{2pt}\hrule\vspace{3pt}
	{\footnotesize\noindent Parameter values: factual-fit threshold $\kappa=1$; degeneracy tolerances $\varepsilon_{\pi}=0.01$ and $\varepsilon_{\tau}=10^{-9}$; RATE weight $\alpha(u)=1$; propensity clipping to $[0.01,0.99]$; confidence level $1-\gamma=0.95$; balance thresholds $\lambda_0=0.10$ (flag) and $\lambda=0.25$ (gate); DR discrepancy $\delta_{\max}=0.10$; adequate overlap, i.e., at most $1\%$ of the units with $\hat g\notin[0.05,0.95]$; at most three generation attempts per report. The main choices are discussed in Appendix~\ref{Appendix:Hyperparameters} and the sensitivity of the gate to its thresholds is examined in Section~\ref{sec:robustness}.\par}
\end{algorithm}

\section{Treatment Effect Estimation Use cases}\label{Sec:Use-cases}

In this section, we formulate two causal inference problems on real-world observational data for showcasing the proposed framework. Each use case specifies a decision-relevant causal estimand, the  assumption required for causal identification, and the policy framing, which governs how model predictions are translated into recommendations.

\subsection{401(k) Eligibility Effect on Net Financial Assets}

401(k) plans are tax-advantaged retirement accounts offered by employers. Whether they create new saving or merely displace saving that households would otherwise have held in other assets is a long-standing policy question \cite{poterba1995401k}, and the 1991 Survey of Income and Program Participation (SIPP) is the standard benchmark for it, including for double/debiased machine learning \cite{chernozhukov2018double}. We estimate the effect of 401(k) eligibility on household net financial assets. The counterfactual question is: \textit{had the same household, with identical income, age, education, family structure, home ownership and pension coverage, been offered (or not offered) a 401(k) plan by its employer, would its net financial assets have been different?}

Causal identification relies on the argument of \cite{poterba1995401k}, adopted in \cite{chernozhukov2018double}: eligibility is set by the employer, and once income and the other covariates are controlled for, it is approximately as good as random, since workers did not choose jobs on the basis of 401(k) availability when the plans were introduced. The principal threat is an unobserved taste for saving correlated with the choice of employer, which is quantified via the E-value. The adjustment set is the standard one of these analyses \cite{poterba1995401k,chernozhukov2018double}. Since eligibility can be extended by employers and by policy (mandates, incentives or auto-enrollment), the induced policy is operationally meaningful: it identifies households for which plan eligibility should be prioritized. Dataset details are provided in Appendix~\ref{Dataset 1}. The use case is formally defined as follows:
\begin{itemize}
	\item \textit{Treatment}: $T \in \{0,1\}$ where $T=1$ indicates that the household is eligible for an employer-sponsored 401(k) plan.
	\item \textit{Outcome}: $Y\in\mathbb{R}$ is net total financial assets in US dollars (larger is beneficial).
	\item \textit{Covariates}: All features described in Table~\ref{Table:Dataset 1}, which are household characteristics.
\end{itemize}

\subsection{Right Heart Catheterization Effect on 30-day Mortality}

\textit{Right heart catheterization} (RHC) \cite{chen2020right} is an invasive hemodynamic monitoring procedure administered at physician discretion in critically ill patients. Despite widespread adoption, its causal effect on survival remains contested: while RHC provides diagnostic information to guide hemodynamic management, it carries procedural risks including arrhythmia, infection, and pulmonary injury~\cite{chen2020right}. Here, we estimate the population-level average treatment effect of RHC administration on 30-day mortality. The counterfactual question is: \textit{had the same critically ill patient, with identical physiological status and comorbidity profile at admission, not received RHC on day one, would 30-day mortality have differed?}

Causal identification relies on unconfoundedness conditional on the observed covariate set, which captures the primary drivers of both RHC indication (severity via APACHE score, hemodynamic instability via mean blood pressure, organ involvement) and mortality (physiological derangements, comorbidities, diagnosis category). The principal threat is confounding by indication: physicians may selectively administer RHC to patients with unmeasured severity markers, and robustness to this threat is quantified via the E-value across multiple models \cite{vanderweele2017sensitivity}. Since RHC is an individually actionable clinical decision, policy recommendations target physician-level patient selection criteria, identifying subgroups for whom RHC is associated with net benefit versus net harm. Dataset details are provided in Appendix~\ref{Dataset 2}. This use case illustrates the framework on a public benchmark and is not intended as clinical guidance. The use case is formally defined as follows:
\begin{itemize}
	\item \textit{Treatment}: $T \in \{0,1\}$ where $T=1$ indicates RHC administration on day 1 of ICU admission and $T=0$ indicates no RHC. 
	\item \textit{Outcome}: $Y \in \{0,1\}$ where $Y=1$ indicates death within 30 days of admission and $Y=0$ indicates survival.
	\item \textit{Covariates}: All features described in Table~\ref{Table:Dataset 2} are used as confounders except the outcome.
\end{itemize}

In both use cases the treatment corresponds directly to a modifiable decision, so policy translation is aligned with the estimated causal contrast.

\section{Experimental Analysis}\label{sec:experiments}

In this section, we apply the proposed evaluation framework to the two causal inference use cases described in the previous section, employing the following candidate treatment effect estimation models, ranging from simple meta-learners to neural and tree-based architectures, in order to illustrate the framework's ability to (i) assess and compare the performance of the candidate models, (ii) select the model favored by the proposed policy-value criterion, and (iii) determine whether the selected model's predictions support actionable policy recommendations and, when they do, generate such recommendations.

\begin{itemize}
	\item \textsc{S-LR} \cite{kunzel2019metalearners}: S-Learner algorithm using Linear Regression as base learner.
	\item \textsc{T-LR} \cite{kunzel2019metalearners}: T-Learner algorithm using Linear Regression as base learner.
	\item \textsc{S-NN} \cite{kunzel2019metalearners}: S-Learner algorithm using $k$-NN as base learner.
	\item \textsc{S-RF} \cite{kunzel2019metalearners}: S-Learner algorithm using Random Forest as base learner.
	\item \textsc{S-GBM} \cite{kunzel2019metalearners}: S-Learner algorithm using Gradient Boosting Machine as base learner.	
	\item \textsc{Dragonnet} \cite{shi2019adapting}: Neural network architecture jointly predicting potential outcomes and propensity scores through shared representation layers with targeted regularization. 
	\item \textsc{Causal Forest} \cite{athey2019generalized}: generalized random forest fitted on residualized outcome and treatment.	
	\item \textsc{DR-Learner} \cite{kennedy2023towards}: regression of doubly robust pseudo-outcomes on the covariates in which $\hat\mu_0$ and $\hat\mu_1$ are its first-stage outcome regressions and $\hat\tau$ its final-stage estimate.	
	\item \textsc{C-XGBoost} \cite{kiriakidou2024c}: Tree-based ensemble model exploiting XGBoost's multi-output capability to learn shared representations for estimating potential outcomes under both treatment and control conditions.
	\item \textsc{C-XGBoost (treg)} \cite{kiriakidou2026c}: Tree-based ensemble model exploiting XGBoost's multi-output capability to learn shared representations for estimating potential outcomes and the propensity score enhanced with targeted regularization.
\end{itemize}

All treatment effect estimation models, except \textsc{Dragonnet} and \textsc{C-XGBoost (treg)}, are only able to estimate the potential outcomes $\hat{\mu}_0(\mathbf{x})$ and $\hat{\mu}_1(\mathbf{x})$, while the propensity score is calculated using a Random Forest model fitted on $\mathcal{D}_{\mathrm{tr}}$ \cite{kunzel2019metalearners,shi2019adapting}. Since a single common $\hat g$ is used when ranking, the differences in $\widehat{\PV}(\pi)$ reflect the induced policy rather than the assignment model. For \textsc{Dragonnet} and \textsc{C-XGBoost (treg)}, which also estimate $\hat g$ natively, the policy value under their native estimate is reported as a sensitivity analysis. In our experiments, 60\% of the data were used for model training ($\mathcal{D}_{\mathrm{tr}}$), 20\% for evaluation ($\mathcal{D}_{\mathrm{ev}}$) and the remaining 20\% for policy development ($\mathcal{D}_{\mathrm{po}}$). Notice that the $60/20/20$ ratio is a common configuration choice rather than a component of the framework. Uncertainty intervals are estimated using $B=1000$ unit-level bootstrap replications  within each evaluation partition. Unless otherwise stated, fitted nuisance functions and model predictions are held fixed during resampling; therefore, the intervals quantify sampling variability conditional on the fitted models and do not propagate uncertainty from nuisance-model estimation or model selection. All hyperparameters are reported in Appendix~\ref{Appendix:Hyperparameters}. The framework is complementary to target trial emulation, which concerns study design, and to libraries such as DoWhy \cite{sharma2020dowhy}, EconML \cite{oprescu2019econml} and CausalML \cite{zhao2023causal}, whose estimators can enter it as candidates.

Finally, the LLM interpretive layer was implemented using \textsc{Claude Sonnet 5.5} (Anthropic); the reports were generated from the saved prompts and passed the validation step of Section~\ref{Sec:LLM} at the first attempt. The interpretive layer is designed to be model-agnostic, namely, it performs no arithmetic and must reproduce pre-computed fields under the rule governance of Section~\ref{Sec:LLM}, so the quantitative conclusions do not depend on the language model. Whether a given model respects these constraints is an empirical question, which the fidelity audit of Section~\ref{sec:robustness} examines for two models. Accordingly, the contribution evaluated here is the methodology and its efficacy on the two use cases, not the relative performance of particular language models. To support reproducibility, the LLM configuration, system prompts \(\mathcal{P}_{\mathrm{eval}}\) and \(\mathcal{P}_{\mathrm{policy}}\), structured input/output schemas, implementation code, and generated reports are provided in the accompanying GitHub repository \footnote{\url{https://github.com/ioannislivieris/treatment_effect_estimation_on_observation_data}}.

{
\subsection{Use case 1: 401(k) Eligibility Effect on Net Financial Assets}

Table~\ref{tab:problem1_evaluation} summarizes model performance for Use case~1. \textsc{S-LR} and \textsc{Dragonnet} are excluded since their induced policies are degenerate (treat-all), while the remaining models pass the factual-fit screen of Eq.~\eqref{Eq:rmse_filter}. Among the eight eligible models, \textsc{S-GBM} is selected by the policy-value criterion, attaining the highest IPW policy value; nevertheless, its margin over the runner-up \textsc{S-RF} is not statistically distinguishable, so the selection is indicative. In particular, the paired differences reveal that \textsc{S-GBM} is clearly ahead only of \textsc{S-NN}, \textsc{Causal Forest} and \textsc{DR-Learner}. Interestingly, the 
criteria disagree: \textsc{T-LR} attains the highest RATE and is also favored by Qini, whereas the DR policy value favors \textsc{S-RF} and DR $\tau$-risk \textsc{C-XGBoost (treg)}; hence, the disagreement is recorded as a selection flag. 

\begin{table}[!ht]
		\centering
		\caption{Treatment effect model evaluation for Use case 1: 401(k) eligibility effect on net financial assets (US\$, beneficial outcome; higher policy values are preferred). Panel B reports the bootstrap standard error and effective sample size (ESS) of the IPW policy value, the DR policy value with its 95\% CI, and the paired bootstrap difference $\widehat{\PV}(\hat\pi_{M^*})-\widehat{\PV}(\hat\pi_M)$ with its 95\% CI.}
		\label{tab:problem1_evaluation}
		\setlength{\tabcolsep}{5pt}
		\renewcommand{\arraystretch}{1}
		
		\begin{tabular}{l|cc|cc|cc}
			\toprule
			& \multicolumn{2}{c}{Policy Value (IPW)} & \multicolumn{2}{c}{Factual RMSE ratio} & \multicolumn{2}{c}{RATE} \\
			\cmidrule(lr){2-3}\cmidrule(lr){4-5}\cmidrule(lr){6-7}
			Model & $\widehat{\PV}(\pi)$ & 95\% CI & RMSE$_0/s_0$ & RMSE$_1/s_1$ & $\hat{\theta}_\alpha$ & $p$-value \\ \midrule
			\textsc{S-LR} & --    & --             & 0.901 & 0.860 & --     & --    \\
			\textsc{T-LR} & 20384 & [15792, 25467] & 0.892 & 0.850 & 18635  & 0.043 \\
			\textsc{S-NN} & 12738 & [10001, 15890] & 0.985 & 0.882 & -2573  & 0.409 \\
			\textsc{S-RF} & 22179 & [17011, 28256] & 0.914 & 0.798 & 4003   & 0.212 \\
			\textsc{S-GBM} & 22281 & [17305, 27816] & 1.053 & 0.843 & 14309  & 0.059 \\
			\textsc{Dragonnet} & --    & --             & 0.959 & 0.930 & 19048  & 0.049 \\
			\textsc{C-XGBoost} & 21096 & [16440, 26024] & 1.043 & 0.770 & 16213  & 0.030 \\
			\textsc{C-XGBoost (treg)} & 21471 & [16864, 26673] & 0.977 & 0.776 & 16449  & 0.029 \\
			\textsc{Causal Forest} & 18445 & [14363, 22222] & 0.941 & 0.909 & 3165   & 0.439 \\
			\textsc{DR-Learner} & 15498 & [11411, 19309] & 1.028 & 0.795 & -2646  & 0.294 \\ \bottomrule
		\end{tabular}
		
		\vspace{1em}
		
		\begin{tabular}{l|cc|cc|cc|c}
			\toprule
			& \multicolumn{2}{c}{IPW precision} & \multicolumn{2}{c}{DR cross-check} & \multicolumn{2}{c}{Diagnostics} & Paired difference \\
			\cmidrule(lr){2-3}\cmidrule(lr){4-5}\cmidrule(lr){6-7}
			Model & SE & ESS & $\widehat{\PV}^{\text{DR}}(\hat\pi_M)$ & 95\% CI & $\delta$ & $E$ & vs.\ $M^*$, 95\% CI \\ \midrule
			\textsc{S-LR} & -- & -- & -- & -- & -- & -- & -- \\
			\textsc{T-LR} & 2521 & 913 & 20574 & [16129, 25407] & 0.003 & 1.539 & $+1897$ [$-966$, $+4719$] \\
			\textsc{S-NN} & 1475 & 1081 & 12280 & [9698, 15354] & 0.007 & 1.554 & $+9543$ [$+4039$, $+15427$]$^\ast$ \\
			\textsc{S-RF} & 2885 & 587 & 20632 & [15557, 25968] & 0.024 & 1.567 & $+102$ [$-2481$, $+2563$] \\
			\textsc{S-GBM} & 2751 & 579 & 20381 & [15580, 25239] & 0.030 & 1.544 & $(M^*)$ \\
			\textsc{Dragonnet} & -- & -- & -- & -- & -- & -- & -- \\
			\textsc{C-XGBoost} & 2565 & 671 & 18884 & [14592, 23450] & 0.035 & 1.610 & $+1185$ [$-1144$, $+3554$] \\
			\textsc{C-XGBoost (treg)} & 2610 & 635 & 20150 & [15912, 24910] & 0.021 & 1.563 & $+810$ [$-1405$, $+3235$] \\
			\textsc{Causal Forest} & 2048 & 581 & 16036 & [12003, 19648] & 0.038 & 1.507 & $+3836$ [$+241$, $+8693$]$^\ast$ \\
			\textsc{DR-Learner} & 2004 & 662 & 15016 & [11030, 18923] & 0.008 & 1.565 & $+6783$ [$+2648$, $+11653$]$^\ast$ \\ \bottomrule
		\end{tabular}
		\begin{tablenotes}\footnotesize
			\item[] $\delta$: standardized IPW--DR discrepancy; $E$: E-value. No $\delta$ exceeds the $0.10$ disagreement reference. $^\ast$ paired 95\% CI excludes zero. \textsc{S-LR} and \textsc{Dragonnet} induce the treat-all policy and are not eligible. All candidates share $\hat g$, with $\mathrm{SMD}^w_{\max}=0.193$ on $\mathcal{D}_{\mathrm{ev}}$. Under its native $\hat g$, \textsc{C-XGBoost (treg)} would attain $\widehat{\PV}=45121$, but that $\hat g$ yields $\mathrm{SMD}^w_{\max}=0.827$ with 55\% of units outside $[0.05,0.95]$; the native $\hat g$ of \textsc{Dragonnet} yields $\widehat{\PV}=29988$ with $\mathrm{SMD}^w_{\max}=0.615$ and nearly all units outside $[0.05,0.95]$. This is why native propensities are not used for ranking.
		\end{tablenotes}
\end{table}

\clearpage

\noindent{}Notice that the selection remains unchanged for $\kappa\in\{0.95,1.05\}$. For \textsc{S-GBM}, the post-selection diagnostics give a maximum weighted standardized mean difference above the $0.10$ reference but within the $0.25$ gate threshold, and close agreement between the IPW and doubly robust estimates ($\delta=0.030$).

As a reference, the policy value of the constant policies was computed with the same estimator on $\mathcal{D}_{\mathrm{ev}}$: treating every household (\$22489) and treating none (\$12724), while the value of current practice is \$17297. The selected \textsc{S-GBM} policy (\$22281), which treats $96\%$ of the households, exceeds treat-none and current practice but not treat-all; accordingly, the paired contrasts on the independent policy partition (see Table~\ref{tab:problem1_policy}) reveal that it is distinguishable from treat-none and current practice, but not from treat-all.

Next, we present the policy development analysis using the selected \textsc{S-GBM} model on the held-out policy partition. Tables~\ref{tab:problem1_policy} and \ref{tab:problem1_recommendations} summarize the policy metrics and the resulting interpretive output.}

\begin{table}[!htbp]
	\centering
	\setlength{\tabcolsep}{2pt}
	\renewcommand{\arraystretch}{1}
	\caption{Policy development analysis for Use case 1 using \textsc{S-GBM} model (US\$).}
	\label{tab:problem1_policy}
	
	\begin{tabular}{L{3.2cm}L{6.cm}L{5cm}}
		\toprule
		Category & Policy Metric & Value \\
		\midrule
		\textit{Population-Level Effect} & ATE, 95\% CI (Wald) & $+8872$, [$+3071$, $+14672$] \\
		& ATE, 95\% CI (bootstrap; cross-fitted) & [$+2653$, $+14438$]; $+8645$, [$+2944$, $+14347$] \\
		\midrule
		\textit{Ranking Quality} & RATE ($\hat\theta_\alpha$), 95\% CI, $p$-value & $+1872$, [$-6568$, $+10311$], $p=0.664$ \\
		\midrule
		\textit{Subgroup Analysis} & CATE$_{\text{high}}$ (top 25\%), 95\% CI & $+16166$, [$+7196$, $+25136$] \\
		& CATE$_{\text{low}}$ (bottom 25\%), 95\% CI & $+9231$, [$-9213$, $+27675$] \\
		\midrule
		\textit{Policy Impact} & $\Delta r_{\text{treat}}$ & $+59.2$~pp ($36.7\%\rightarrow95.9\%$) \\
		& $\Delta\PV$ (IPW), 95\% CI & $+5208$, [$+1476$, $+9453$] \\
		& $\widehat{\PV}(\hat\pi_{M^*})-\widehat{\PV}(\text{treat-all})$, 95\% CI & $-657$, [$-3595$, $+4046$] \\
		& $\widehat{\PV}(\hat\pi_{M^*})-\widehat{\PV}(\text{treat-none})$, 95\% CI & $+8874$, [$+3191$, $+14282$] \\
		\midrule
		\textit{Diagnostics} & $\mathrm{SMD}^w_{\max}$; share outside overlap & $0.136$; $0.05\%$ \\
		& $\Delta\PV$ (DR), 95\% CI; $\delta$ & $+4608$, [$+1595$, $+7977$]; $0.009$ \\
		& $\Delta\PV$ (DR, cross-fitted), 95\% CI & $+5203$, [$+2129$, $+8276$] \\
		& E-value (point / CI-limit) & $1.507$ / $1.253$ \\
		\midrule
		\textit{Decision} & Gate $\mathcal{A}$, value flag $\mathcal{V}$ & $1$, $1$ \\
		\bottomrule
	\end{tabular}
\end{table}

\begin{table}[!htbp]
	\centering
	\setlength{\tabcolsep}{2pt}
	\renewcommand{\arraystretch}{1}
	\caption{Recommendations issued by the interpretive layer for Use case~1, reproduced from Section~3 of the generated report.}
	\label{tab:problem1_recommendations}
	{
	\begin{tabular}{L{3.0cm} L{12cm}}
		\toprule
		Recommendation issued & Statement generated \\ \midrule
		Extend 401(k) eligibility through a broad, population-wide employer programme, without relying on the model to pick households
		& Policy makers and employer-incentive programme leads can pursue wider employer provision of plans across the working population, rather than choosing households or employers according to the tool's individual-level suggestions, because the tool has not been shown to tell apart who would benefit more. \textit{What to expect}: the broad effect of eligibility points toward better outcomes and the reallocated policy points toward better outcomes, and this is distinguishable from current practice in these data, but this rests on observational data and does not establish a future benefit. \\ \midrule
		Re-test the tool on a new, independent group of households before using it to prioritise anyone
		& Programme evaluators should run the tool alongside current practice on fresh data and record whether the households it flags do in fact fare differently, before it informs any decision about particular households or employers. \textit{What to expect}: no targeted benefit to any identifiable group can be claimed yet, because no agreed standard for a meaningful difference was supplied and the tool is not yet calibrated for deciding about individual households. \\ \midrule
		Phase in any change to who is offered plans, and monitor it, rather than switching all at once
		& The suggested pattern would cover a substantially larger share of households than today, so programme managers should stage any extension in steps, check employer and administrative capacity at each step, and review outcomes before widening further. \textit{What to expect}: the suggested reallocation points toward better outcomes and this is distinguishable from current practice in these data, but the shift is very large and the evidence is retrospective, so a staged approach is needed to confirm it holds in practice. \\
		\bottomrule
		\multicolumn{2}{p{12.5cm}}{\footnotesize Reproduced verbatim (including the British spelling of the generated text) from Section~3 of the generated report, which the system prompt confines to a figure-free, non-technical register; the supporting quantities are given in Table~\ref{tab:problem1_policy}.}
	\end{tabular}}
\end{table}

On the independent policy partition, the selected model provides evidence that 401(k) eligibility increases net financial assets by $\$8872$ on average, which is in line with the estimates of \cite{chernozhukov2018double} on the same data. The pre-specified evidence criteria are satisfied ($\mathcal{A}=1$) and the model-induced policy improves on current practice ($\mathcal{V}=1$); therefore, recommendations are issued. However, the gain arises from extending eligibility rather than from household-level targeting: the policy covers $95.9\%$ of the households and is not distinguishable from treat-all, while RATE provides no evidence of heterogeneity; the high-benefit subgroup effect excludes zero, but its interval overlaps that of the low-benefit subgroup. The robustness diagnostics are reassuring, since the doubly robust contrast and its cross-fitted version also favor the induced policy with intervals excluding zero. Nevertheless, the E-value at the confidence limit is low ($1.253$), indicating that the effect remains vulnerable to unmeasured confounding. Hence, the appropriate policy implication is a broader and gradually evaluated extension of eligibility, rather than the targeting of specific households.

\subsection{Use case 2: Right Heart Catheterization on 30-day Mortality}

Table~\ref{tab:problem2_evaluation} presents model performance on Use case~2. \textsc{S-LR} is excluded prior to ranking as a degenerate (treat-none) policy, while \textsc{S-NN} and \textsc{Dragonnet} fail the factual-fit screen, with both treatment-arm RMSE ratios exceeding one. Among the seven eligible models, \textsc{T-LR} is selected by the policy-value criterion, attaining the lowest IPW policy value; nevertheless, none of the paired differences excludes zero, so the selection is indicative. No eligible model attains a RATE whose interval excludes zero, although the highest RATE also belongs to \textsc{T-LR}. Regarding the alternative selectors, the DR policy value also favors \textsc{T-LR}, whereas Qini favors \textsc{C-XGBoost} and DR $\tau$-risk \textsc{S-RF}; the selection is unchanged for $\kappa=1.05$ but switches to the runner-up \textsc{C-XGBoost} for $\kappa=0.95$, consistent with near-equivalent candidates. The post-selection diagnostics show close IPW--DR agreement ($\delta=0.001$), but a maximum weighted standardized mean difference of $0.245$, which is close to the $0.25$ gate threshold.

\begin{table}[!t]
		\centering
		\caption{Treatment effect model evaluation for Use case 2: Right heart catheterization on 30-day mortality in critically ill patients. For adverse outcomes lower policy values are preferred. Panel B as in Table~\ref{tab:problem1_evaluation}, including the paired difference with $M^*$.}
		\label{tab:problem2_evaluation}
		\setlength{\tabcolsep}{5pt}
		\renewcommand{\arraystretch}{1}
		
		\begin{tabular}{l|cc|cc|cc}
			\toprule
			& \multicolumn{2}{c}{Policy Value (IPW)} & \multicolumn{2}{c}{Factual RMSE ratio} & \multicolumn{2}{c}{RATE} \\
			\cmidrule(lr){2-3}\cmidrule(lr){4-5}\cmidrule(lr){6-7}
			Model & $\widehat{\PV}(\pi)$ & 95\% CI & RMSE$_0/s_0$ & RMSE$_1/s_1$ & $\hat{\theta}_\alpha$ & $p$-value \\ \midrule
			\textsc{S-LR} & --    & --             & 0.944 & 0.960 & --     & --    \\
			\textsc{T-LR} & 0.321 & [0.285, 0.363] & 0.950 & 0.965 & 0.014  & 0.590 \\
			\textsc{S-RF} & 0.330 & [0.292, 0.369] & 0.930 & 0.938 & 0.000  & 0.998 \\
			\textsc{S-NN} & --    & --             & 1.066 & 1.021 & --     & --    \\
			\textsc{S-GBM} & 0.351 & [0.312, 0.391] & 0.938 & 0.956 & -0.040 & 0.160 \\
			\textsc{Dragonnet} & --    & --             & 1.116 & 1.096 & --     & --    \\
			\textsc{C-XGBoost} & 0.323 & [0.281, 0.368] & 0.935 & 0.971 & -0.005 & 0.877 \\
			\textsc{C-XGBoost (treg)} & 0.328 & [0.288, 0.371] & 0.933 & 0.945 & -0.003 & 0.908 \\
			\textsc{Causal Forest} & 0.337 & [0.298, 0.376] & 0.926 & 0.950 & -0.011 & 0.670 \\
			\textsc{DR-Learner} & 0.340 & [0.302, 0.379] & 0.919 & 0.951 & 0.004  & 0.884 \\ \bottomrule
		\end{tabular}
		
		\vspace{1em}
		
		\begin{tabular}{l|cc|cc|cc|c}
			\toprule
			& \multicolumn{2}{c}{IPW precision} & \multicolumn{2}{c}{DR cross-check} & \multicolumn{2}{c}{Diagnostics} & Paired difference \\
			\cmidrule(lr){2-3}\cmidrule(lr){4-5}\cmidrule(lr){6-7}
			Model & SE & ESS & $\widehat{\PV}^{\text{DR}}(\hat\pi_M)$ & 95\% CI & $\delta$ & $E$ & vs.\ $M^*$, 95\% CI \\ \midrule
			\textsc{S-LR} & -- & -- & -- & -- & -- & -- & -- \\
			\textsc{T-LR} & 0.020 & 557 & 0.321 & [0.286, 0.361] & 0.001 & 1.346 & $(M^*)$ \\
			\textsc{S-RF} & 0.019 & 656 & 0.333 & [0.298, 0.368] & 0.007 & 1.116 & $-0.009$ [$-0.038$, $+0.022$] \\
			\textsc{S-NN} & -- & -- & -- & -- & -- & -- & -- \\
			\textsc{S-GBM} & 0.021 & 534 & 0.353 & [0.318, 0.391] & 0.005 & 1.215 & $-0.030$ [$-0.063$, $+0.002$] \\
			\textsc{Dragonnet} & -- & -- & -- & -- & -- & -- & -- \\
			\textsc{C-XGBoost} & 0.022 & 531 & 0.322 & [0.287, 0.363] & 0.000 & 1.341 & $-0.002$ [$-0.034$, $+0.029$] \\
			\textsc{C-XGBoost (treg)} & 0.021 & 525 & 0.326 & [0.292, 0.365] & 0.006 & 1.234 & $-0.008$ [$-0.035$, $+0.020$] \\
			\textsc{Causal Forest} & 0.020 & 585 & 0.336 & [0.300, 0.373] & 0.001 & 1.178 & $-0.016$ [$-0.044$, $+0.015$] \\
			\textsc{DR-Learner} & 0.020 & 569 & 0.343 & [0.308, 0.379] & 0.006 & 1.116 & $-0.019$ [$-0.045$, $+0.007$] \\ \bottomrule
		\end{tabular}
		\begin{tablenotes}\footnotesize
			\item[]
			The outcome is binary and adverse; therefore, lower policy values indicate
			better expected outcomes. Policy-value confidence intervals are based on
			unit-level bootstrap resampling with fitted predictions and propensity
			scores held fixed. $^\ast$ paired 95\% CI excludes zero; a negative paired difference favors $M^*$.
		\end{tablenotes}
\end{table}

The same references were computed for this use case: treating every patient ($0.348$), treating none ($0.328$) and current practice ($0.334$). The selected \textsc{T-LR} policy ($0.321$) attains a lower expected mortality than all three; nevertheless, none of the corresponding paired contrasts on the independent policy partition excludes zero (see Table~\ref{tab:problem2_policy}), and the contrast with treat-none even changes sign between partitions ($-0.007$ on $\mathcal{D}_{\mathrm{ev}}$, $+0.012$ on $\mathcal{D}_{\mathrm{po}}$), consistent with a treatment whose benefit ranking is not distinguishable from zero.

Next, we present the policy development analysis using the selected \textsc{T-LR} model on the held-out policy partition. Table~\ref{tab:problem2_policy} reports the policy metrics and Table~\ref{tab:problem2_recommendations} the resulting interpretive output.

\begin{table}[!htbp]
	\centering
	\setlength{\tabcolsep}{2pt}
	\renewcommand{\arraystretch}{1}
	\caption{Policy development analysis for Use case 2 using \textsc{T-LR} model}
	\label{tab:problem2_policy}
	{
	\begin{tabular}{L{3.2cm}L{6.cm}L{5cm}}
		\toprule
		Category & Policy Metric & Value \\
		\midrule
		\textit{Population-Level Effect} & ATE, 95\% CI (Wald) & $+0.059$, [$+0.007$, $+0.110$] \\
		& ATE, 95\% CI (bootstrap; cross-fitted) & [$+0.010$, $+0.110$]; $+0.057$, [$+0.004$, $+0.110$] \\
		\midrule
		\textit{Ranking Quality} & RATE ($\hat\theta_\alpha$), 95\% CI, $p$-value & $+0.016$, [$-0.037$, $+0.069$], $p=0.551$ \\
		\midrule
		\textit{Subgroup Analysis} & CATE$_{\text{high}}$ (top 25\%), 95\% CI & $-0.001$, [$-0.109$, $+0.108$] \\
		& CATE$_{\text{low}}$ (bottom 25\%), 95\% CI & $+0.107$, [$-0.002$, $+0.216$] \\
		\midrule
		\textit{Policy Impact} & $\Delta r_{\text{treat}}$ & $-8.9$~pp ($37.2\%\rightarrow28.3\%$) \\
		& $\Delta\PV$ (IPW), 95\% CI & $-0.006$, [$-0.036$, $+0.025$] \\
		& $\widehat{\PV}(\hat\pi_{M^*})-\widehat{\PV}(\text{treat-all})$, 95\% CI & $-0.038$, [$-0.092$, $+0.013$] \\
		& $\widehat{\PV}(\hat\pi_{M^*})-\widehat{\PV}(\text{treat-none})$, 95\% CI & $+0.012$, [$-0.015$, $+0.044$] \\
		\midrule
		\textit{Diagnostics} & $\mathrm{SMD}^w_{\max}$; share outside overlap & $0.365$; $0.0\%$ \\
		& $\Delta\PV$ (DR), 95\% CI; $\delta$ & $-0.011$, [$-0.039$, $+0.016$]; $0.012$ \\
		& $\Delta\PV$ (DR, cross-fitted), 95\% CI & $-0.011$, [$-0.040$, $+0.017$] \\
		& E-value (point / CI-limit) & $1.667$ / $1.177$ \\
		\midrule
		\textit{Decision} & Gate $\mathcal{A}$ (failing criterion), $\mathcal{V}$ & $0$ ($\mathrm{SMD}^w_{\max}>0.25$), $0$ \\
		\bottomrule
		\multicolumn{3}{L{12.5cm}}{\footnotesize
			The outcome is binary and adverse; therefore, negative treatment effects and lower policy values indicate improved outcomes.}
	\end{tabular}}
	
	\vspace{1em}
	
	\caption{LLM-generated output for Use case~2. The actionability gate is not satisfied, so the interpretive layer withholds recommendations and issues a redirect.}
	\label{tab:problem2_recommendations}
	{
	\begin{tabular}{L{3.0cm} L{12cm}}
		\toprule
		Framework output & Statement generated \\
		\midrule
		Withhold policy recommendations
		& The evidence on this split does not meet the pre-specified conservative standard for translating a result into a policy. After weighting, the covariates remain too imbalanced for the contrasts to be read as a clean comparison of treated and untreated patients. No reallocation or subgroup recommendation is therefore issued. \\ \midrule
		Repair the observational comparison before re-running the policy analysis
		& Re-estimate the propensity model with a richer specification or different weighting (for example overlap or entropy weighting, or a flexible propensity model) targeting max weighted SMD <= 0.25, especially for cat1=COPD, pafi1, cat1=MOSF w/Sepsis and resp. [\dots] The gate should be evaluated afresh, and passing it would not be assumed in advance. \\ \midrule
		Restrict to a clinically defined contrast
		& Reformulate the question as a narrower, clinically defined contrast, for example RHC versus no RHC within a single admission diagnostic category such as COPD. [\dots] Pre-specify the covariate balance requirement. \\ \midrule
		Move toward prospective or quasi-experimental evidence
		& Run a prospective or pragmatic comparison, such as a stepped-wedge, cluster-randomised or registry-embedded trial in which RHC use is randomised or protocolised for clinically defined strata. This removes dependence on observed-confounder adjustment, which is the central weakness for confounding by indication. \\
		\bottomrule
		\multicolumn{2}{p{12.5cm}}{\footnotesize Abridged from Section~4 of the generated report, which passed the checks of Section~\ref{Sec:LLM} at the first attempt. Any remedy, including reweighting, requires recomputing all gate inputs; Section~\ref{sec:robustness} shows that entropy balancing does not lead to $\mathcal{A}=1$.}
	\end{tabular}}
\end{table}

In contrast to Use case~1, the population-level effect is statistically significant and adverse: RHC is associated with a $5.9$ percentage-point increase in 30-day mortality against a control-arm risk of $30.7\%$. This recovers, in sign and approximate magnitude, the effect reported in \cite{connors1996effectiveness,hirano2001estimation}; since these analyses use the same cohort, the agreement serves only as a consistency check of the ATE. The model-induced policy narrows treatment from $37.2\%$ to $28.3\%$, but it is not distinguishable from current practice, while RATE provides no evidence of heterogeneity and the intervals of both subgroup effects include zero. More importantly, the actionability gate is not satisfied ($\mathcal{A}=0$), since the maximum weighted standardized mean difference is $0.365$, above the $0.25$ threshold (the COPD indicator, with pafi1 also above $0.25$; Figure~\ref{fig:love}b), despite a significant ATE, agreeing estimators and adequate overlap. Therefore, the interpretive layer withholds recommendations and issues a redirect (Table~\ref{tab:problem2_recommendations}). This decision is not an artifact of a single threshold or propensity model, since it persists under every alternative threshold and under entropy balancing, and no policy is adopted in any of the 50 repeated splits (Section~\ref{sec:robustness}); notably, when entropy balancing removes the imbalance, the adverse effect is no longer distinguishable from zero. Thus, the two use cases lead to different decisions: in the first, the evidence criteria are met and translation proceeds; in the second, inadequate confounding control blocks translation. This is precisely the discrimination the framework is designed to make.

{
\subsection{Robustness and Validation}\label{sec:robustness}

In this section, we evaluate the validity and robustness of the proposed framework in three parts: (i) a validation on semi-synthetic data with known treatment effects; (ii) a stability analysis on the real data of each use case; and (iii) a sensitivity analysis of the actionability gate, together with a fidelity audit of the LLM-generated reports.

In the sequel, we conduct an end-to-end validation of the proposed approach using a semi-synthetic dataset with known treatment effects. Following Wendling et al.~\cite{wendling2018comparing}, the covariates and treatment assignment of Use case~1 are retained and only the outcomes are simulated. Thus, the confounding and overlap of the real study are preserved, while the true treatment effect of each household is known. More specifically, the outcome is generated by
\begin{align*}
	Y&=\mu_0(\mathbf{x})+T\,\tau(\mathbf{x})+\varepsilon,\qquad \varepsilon\sim N(0,30000^2),\\
	\mu_0(\mathbf{x})&=10^4\,(z_{\mathrm{inc}}+0.5z_{\mathrm{age}}+0.2z_{\mathrm{educ}}+0.8x_{\mathrm{IRA}}+0.3x_{\mathrm{home}}),
\end{align*}
where $\mu_0(\mathbf{x})$ is the expected outcome without eligibility, $\tau(\mathbf{x})$ is the true treatment effect, $z$ denotes a standardized covariate (income, age, education) and $x$ a binary one (IRA participation, home ownership). Next, we consider four scenarios, which differ only in $\tau(\mathbf{x})$: (i) \textit{heterogeneous benefit}, where the effect increases with income and is positive for most households; (ii) \textit{crossing effects}, where higher-income households gain and lower-income households lose, so that the average effect is close to zero; (iii) \textit{null effect}, where the treatment has no effect; and (iv) \textit{uniform harm}, where the treatment harms all households equally.

Each scenario is replicated 25 times with new noise and a new random split (common to all scenarios). In each replication, the candidate models are trained (except \textsc{Dragonnet}, which is ineligible in both use cases and is omitted from this and the following analysis for its run time), $M^*$ is selected in Phase~1, and $\mathcal{A}$ and $\mathcal{V}$ are computed in Phase~2 (with 200 bootstrap replications). Since the true effects are known, we examine whether the ATE interval contains the true ATE, whether $M^*$ is the candidate whose policy has the highest true value, and whether the induced policy is adopted ($\mathcal{A}=\mathcal{V}=1$) only when it truly improves on current practice.

Table~\ref{tab:semisynthetic} summarizes the results. The ATE interval contained the true ATE in $96\%$ of the replications. In Phase~1, $M^*$ was the truly best candidate in only $20$--$36\%$ of the replications with a non-zero effect ($4\%$ under the null effect, where all policies have the same true value); nevertheless, the resulting loss in policy value was small (median of at most $\$145$ per household, compared with a median gain over current practice of $\$1900$--$\$3800$ in the three scenarios with a non-zero effect). Hence, several candidates induce policies of nearly equal value. In Phase~2, the induced policy was adopted in 24 of 25 replications under heterogeneous benefit and in 17 of 25 under uniform harm, where the gain comes from withholding the treatment; in 8 of the 9 remaining replications of these two scenarios, the gate was met but $\mathcal{V}=0$. Under the null effect, where no policy can improve on current practice, no policy was adopted: the gate was met in one replication (false-positive rate of $4\%$), but with $\mathcal{V}=0$. In contrast, $\mathcal{V}=1$ in 3 of these 25 replications, whereas the DR contrast was significant in only one; hence, the value flag is not reliable on its own. Under crossing effects, the induced policy was truly beneficial but was adopted only once, since gains and losses cancel out and the ATE interval includes zero in the other 24 replications. Overall, a beneficial policy was not adopted in 33 of the 75 replications in which it existed (false-negative rate of $44\%$), 24 of them under crossing effects, which reflects the conservative design of the gate (Section~\ref{sec:policy_dev}).

\begin{table}[!htbp]
	\centering
	\caption{Semi-synthetic validation (25 replications per scenario). Best: share selecting the truly best candidate; Regret: median true policy value of the best candidate minus that of $M^*$ (US\$); $\mathcal{V}^{\mathrm{DR}}=1$: share in which the 95\% CI of the DR value contrast lies above zero (reported, not used by the gate); Adopted: $\mathcal{A}=\mathcal{V}=1$.}
	\label{tab:semisynthetic}
	\setlength{\tabcolsep}{2.8pt}
	
	\begin{tabular}{llcccccc}
		\toprule
		Scenario & $\tau(\mathbf{x})$ (US\$) & Best & Regret & $\mathcal{A}=1$ & $\mathcal{V}=1$ & $\mathcal{V}^{\mathrm{DR}}=1$ & Adopted \\
		\midrule
		Heterogeneous benefit & $8000+8000z_{\mathrm{inc}}$ & 0.24 & 86  & 1.00 & 0.96 & 0.96 & 0.96 \\
		Crossing effects      & $12000z_{\mathrm{inc}}$     & 0.36 & 39  & 0.04 & 1.00 & 1.00 & 0.04 \\
		Null effect           & $0$                         & 0.04 & 0   & 0.04 & 0.12 & 0.04 & 0.00 \\
		Uniform harm          & $-6000$                     & 0.20 & 145 & 0.96 & 0.68 & 0.84 & 0.68 \\
		\bottomrule
	\end{tabular}
\end{table}

Next, we examine the stability of the framework on the real data of both use cases. To this end, the whole pipeline, including propensity tuning and model refitting, was repeated over 50 random splits of each dataset. In Use case~1, $M^*$ varied among near-equivalent candidates (\textsc{S-RF} in 15 splits, \textsc{S-GBM} in 13, \textsc{Causal Forest} in 10, others in 12), while $\mathcal{A}=\mathcal{V}=1$ in 33 splits, with the gate failing in 8 splits, always on the ATE interval. $\Delta\PV$ was favorable and significant in 36 splits and the DR contrast in 35, including 31 of the 33 splits with $\mathcal{A}=\mathcal{V}=1$. In Use case~2, $M^*$ varied across seven models, and $\mathcal{A}=1$ in only one split, where $\mathcal{V}=0$, so that no policy was adopted in any split; balance failed in 46 splits and the ATE interval included zero in 35. RATE was significant in 5 splits of Use case~1 and in 3 of Use case~2. Hence, the decision of Use case~2 is stable, whereas that of Use case~1 holds in two thirds of the partitions and lies close to the decision boundary.

As regards the sensitivity of the gate, varying one threshold at a time (ATE interval at $90$, $95$ and $99\%$; $\delta_{\max}\in\{0.05,0.10,0.15,0.20\}$; $\lambda\in\{0.10,0.15,0.20,0.25,0.30\}$; overlap share in $\{0.5,1,5,10\}\%$), $\mathcal{A}$ in Use case~1 changes only at the strictest balance threshold ($\lambda=0.10$), whereas in Use case~2 $\mathcal{A}=0$ at every setting examined and would become $1$ only for $\lambda$ above the observed $0.365$, beyond the conventional range. As a calibration check of the benefit scores, the best-linear-predictor test \cite{chernozhukov2018generic}, applied to the AIPW scores on $\mathcal{D}_{\mathrm{po}}$ (so that, unlike in a randomized experiment, it relies on $\hat g$ and unconfoundedness), gives a heterogeneity slope whose interval includes zero in both use cases ($\beta_2=1.01$, $[-1.58,3.59]$ and $\beta_2=0.31$, $[-0.23,0.84]$), in line with the non-significant RATE, although the wide interval of Use case~1 makes the test weakly informative there. The bootstrap and cross-fitted ATE intervals leave $(\mathcal{A},\mathcal{V})$ unchanged. The gate inputs were also recomputed with entropy-balancing weights $w$ \cite{hainmueller2012entropy}, normalized to sum to $n$ in each arm, with overlap evaluated on the implied propensity scores ($1/w$ for treated and $1-1/w$ for control units). In Use case~1, the ATE and $\Delta\PV$ remain significant, but $6.5\%$ of the implied scores fall outside $[0.05,0.95]$, so $\mathcal{A}=0$ through the overlap criterion alone. In Use case~2, balance is achieved ($\mathrm{SMD}^w_{\max}=0.061$), but the ATE falls from $+0.059$ to $+0.019$ ($[-0.056,+0.094]$) and $22.8\%$ of the implied scores fall outside $[0.05,0.95]$; hence, recommendations remain withheld and the adverse effect is not robust to how confounding is controlled. The weights of the primary analysis are moderate (Appendix~\ref{app:weights}). Finally, regarding the fidelity of the LLM interpretive layer, the saved prompts of both use cases were submitted three times to each of two language models, \textsc{Claude Sonnet 5.5} and \textsc{GPT-4.1} (24 reports, without the validation step of Section~\ref{Sec:LLM}). Of the $2174$ numbers in the reports, only two (one in each of two \textsc{GPT-4.1} Phase~1 reports) are unsupported by the input ($88\%$ and $82\%$ verbatim, respectively, the rest rounded to the digits shown); every Phase~1 report names the correct $M^*$, and every issued recommendation section is free of figures, matches the certainty wording of $\mathcal{V}$ and has at most three recommendations. Every report handles the gate correctly; the validation step would reject the two reports with unsupported numbers, and the gate is in any case enforced in code.}

\section{Discussion and Conclusions}\label{Sec:conclusions}

The main contribution of this research is a decision-oriented framework for evaluating candidate treatment-effect models on real-world observational data, assessing the credibility of their induced policies, and determining when observational evidence is sufficiently robust to support policy translation. Importantly, the framework is designed not only to identify potentially actionable policies but also to withhold recommendations when overlap, estimator agreement, or other causal diagnostics indicate insufficient evidence. The proposed framework operates in two sequential phases: The first phase ranks candidate models by decision-making utility via IPW-based policy value estimation \cite{athey2021policy,dudik2014doubly}, excludes degenerate policies and models with inadequate factual fit and characterizes treatment effect heterogeneity capture via the rank-weighted average treatment effect (RATE) diagnostic \cite{yadlowsky2021evaluating}, all without requiring counterfactual ground truth. The second phase translates the selected model's predictions into implementable recommendations through population-level ATE estimation, quantile-based subgroup analysis, and quantified policy impact assessment. A notable feature of the proposed framework is the LLM interpretive layer, which bridges the gap between numerical outputs and practitioner-accessible reports by enforcing explicit rule governance through structured system prompts, which restrict the generated reports to the pre-computed quantities and verdicts and constrain their interpretive variability.

The framework was applied to two use cases with contrasting evidentiary profiles. In Use case 1, all gate criteria were met in the primary split, allowing recommendations to be issued; however, the observed gain came from extending eligibility rather than targeting, since the resulting was not distinguishable from treat-all and no treatment-effect heterogeneity was detected. Accordingly, the scope of the recommendations was limited. In Use case 2, the adverse ATE was statistically significant, but residual imbalance prevented its translation into a recommendation. Moreover, under entropy balancing, the point estimate fell from $+0.059$ to $+0.019$, highlighting the sensitivity of the estimated effect to the approach used to control for confounding. These findings underscore the need to distinguish between population-average effects, individualized treatment effects and policy-value evidence.
	
The semi-synthetic experiments further clarify the framework's capabilities and limitations. Across all replications, the gate did not adopt a policy without a true gain, although this conservative behavior came at the cost of withholding policies whose value depended on offsetting treatment effects. In addition, the experiments showed that the IPW value flag alone is not a calibrated test, while model selection among near-equivalent candidates is unstable but has little impact on policy value. Finally, the repeated-split analysis confirmed that the withholding decision in Use case 2 is stable, whereas the positive decision in Use case 1 is less robust: it holds in two thirds of the partitions and in only 62\% of the partitions is the DR value contrast also statistically significant.

Nevertheless, certain limitations should be acknowledged. The causal assumptions of unconfoundedness, positivity and consistency are inherently untestable, and residual unmeasured confounding cannot be excluded despite the E-value diagnostics. Nuisance functions ($\hat\mu_0$, $\hat\mu_1$, $\hat g$) were fitted once on $\mathcal{D}_{\text{tr}}$, with cross-fitting only as a sensitivity analysis, so the nominal intervals propagate neither nuisance-estimation nor model- and threshold-selection uncertainty. The IPW policy value remains sensitive to extreme propensity scores, and treatment imbalance can inflate variance even when the doubly robust cross-check agrees. Results are contingent on the candidate pool and hyperparameter choices, which could shift Phase~1 rankings and downstream recommendations. While the quantitative pipeline is deterministic and rule-governed, the choice of LLM and prompt formulation affects the narrative; our fidelity audit is automated, covers two models and was run only with complete inputs, so the behavior of the layer under missing or malformed fields was not tested,  as stress-testing the language model was not a main aim of this work, and neither a comparison with a deterministic template nor an expert evaluation of clarity was performed. Finally, the semi-synthetic validation uses one covariate distribution and four outcome scenarios, so its error rates are indicative rather than general.

Our future work is concentrated on several directions for further enhancing the proposed framework. A first priority is prospective policy evaluation through temporal or external validation and, where feasible, randomized or quasi-experimental policy testing. A further extension is the direct incorporation of doubly robust policy value estimation into the model ranking step, reducing sensitivity to propensity misspecification under treatment imbalance. Replacing quantile-based subgroup partitioning with data-adaptive methods, such as causal trees or policy trees, is expected to improve both the interpretability and stability of high-benefit subgroup boundaries. A natural methodological upgrade is to propagate selection uncertainty, e.g., by repeated cross-fitting of the whole selection-plus-estimation procedure. Finally, applying the proposed framework to multi-site observational registries with temporal validation splits is a primary aim of our future work, testing generalizability beyond the single-cohort, single-period settings examined here and enabling assessment of the temporal stability of model-driven policy recommendations under distribution shift.

\paragraph{Author contributions.} Methodology, N.K. and I.E.L.; validation, N.K. and I.E.L.; formal analysis, I.E.L. and T.K.; investigation, N.K. and I.E.L.; writing--original draft preparation, N.K. and I.E.L.; writing--review and editing, N.K., I.E.L. and T.K.; visualization, I.E.L.; supervision, I.E.L. and T.K.; project administration, I.E.L.

\paragraph{Funding.} This research received no external funding.

\paragraph{Institutional review board statement.} Not applicable.

\paragraph{Informed consent statement.} Not applicable.

\paragraph{Data availability statement.} Both datasets are public: the 401(k) dataset is available at \url{https://github.com/VC2015/DMLonGitHub/raw/master/sipp1991.dta} and the ``Right Heart Catheterization Effect on 30-day Mortality'' dataset is available at \url{https://hbiostat.org/data/repo/rhc.csv}. Code, prompts, generated reports and all results are available in the GitHub repository given in Section~\ref{sec:experiments}..

\paragraph{Conflicts of interest.} The authors declare no conflicts of interest.

\bibliographystyle{unsrtnat}
\bibliography{bibliography}

\newpage
\appendix
\renewcommand{\thetable}{A\arabic{table}}\setcounter{table}{0}
\renewcommand{\thefigure}{A\arabic{figure}}\setcounter{figure}{0}

\section{Datasets}

{
\subsection{401(k) Eligibility Effect on Net Financial Assets Dataset}\label{Dataset 1}

For this use case, we employ the public extract of the 1991 Survey of Income and Program Participation used in \cite{poterba1995401k,chernozhukov2018double}, comprising 9915 households whose reference person is aged 25--64 and employed, with no self-employed member; $37.1\%$ of households are eligible. The extract has no missing values, and no imputation or exclusion was applied. Table~\ref{Table:Dataset 1} presents the covariates.

\begin{table}[!ht]
	\centering
	\caption{Dataset features and value ranges -- Use case 1}
	\label{Table:Dataset 1}
	\setlength{\tabcolsep}{5pt}
	\renewcommand{\arraystretch}{1.1}
	\begin{tabular}{@{}lllp{5.5cm}@{}}
		\toprule
		Category & Feature & Type & Description \\
		\midrule
		\multirow{5}{*}{\textit{Demographic}}
		& Age              & Continuous & Age of the reference person (years) \\
		& Education        & Continuous & Years of schooling \\
		& Family size      & Discrete   & Household members \\
		& Married          & Binary     & Married reference person \\
		& Two earners      & Binary     & Two-earner household \\
		\midrule
		\multirow{4}{*}{\textit{Financial}}
		& Income           & Continuous & Annual family income (US\$) \\
		& DB pension       & Binary     & Covered by a defined-benefit pension \\
		& IRA              & Binary     & Participates in an individual retirement account \\
		& Home owner       & Binary     & Owns a home \\
		\midrule
		\textit{Treatment} & 401(k) eligibility & Binary & Employer offers a 401(k) plan \\
		\textit{Outcome} & Net financial assets & Continuous & Net total financial assets (US\$) \\
		\bottomrule
	\end{tabular}
\end{table}
}

\subsection{Right Heart Catheterization Effect on 30-day Mortality Dataset}
\label{Dataset 2}

For this use case, we employ the SUPPORT (Study to Understand Prognoses and Preferences for Outcomes and Risks of Treatments) dataset \cite{connors1996effectiveness}, comprising 5735 critically ill patients admitted to five US teaching hospitals between 1989 and 1994.  Data sources include medical records, clinical measurements, and the National Death Index. The dataset contains complete admission-day physiological measurements, demographic characteristics, and comorbidity indicators with no missing values across the covariates used in this analysis; hence no imputation was required. Each patient contributes a single admission. Table~\ref{Table:Dataset 2} presents the covariates organized into demographic, clinical, and physiological categories. The outcome variable is 30-day mortality, recorded as a binary indicator.
\begin{table}[!ht]
	\centering
	\caption{Dataset features and value ranges -- Use case 2}
	\label{Table:Dataset 2}
	\setlength{\tabcolsep}{5pt}
	\renewcommand{\arraystretch}{1.1}
	\begin{tabular}{@{}lllp{5.5cm}@{}}
		\toprule
		Category & Feature & Type & Description \\
		\midrule
		\multirow{5}{*}{\textit{Demographic}}
		& Age        & Continuous & Years \\
		& Sex        & Binary     & Male, Female \\
		& Race       & Nominal    & White, Black, Other \\
		& Income     & Ordinal    & $<$\$11k, \$11--25k, 
		\$25--50k, $>$\$50k \\
		& Education  & Continuous & Years of schooling \\
		\midrule
		\multirow{3}{*}{\textit{Clinical}}
		& Primary disease   & Nominal        & ARF, CHF, COPD, Cirrhosis, 
		Colon cancer, Coma, Lung cancer, 
		MOSF w/Malignancy, MOSF w/Sepsis \\
		& Cancer status     & Nominal        & No, Yes, Metastatic \\
		& Comorbidities     & Binary$\times$9 & Cardiac, CHF, Dementia, 
		Chronic pulmonary disease, 
		Renal, Liver, Malignancy, 
		Immunosuppression, AMI history \\
		\midrule
		\multirow{8}{*}{\textit{Physiological}}
		& APACHE score      & Continuous & Severity of illness index \\
		& Mean BP           & Continuous & mmHg \\
		& Heart rate        & Continuous & beats/min \\
		& Respiratory rate  & Continuous & breaths/min \\
		& Temperature       & Continuous & $^\circ$C \\
		& PaO$_2$/FiO$_2$  & Continuous & Oxygenation ratio \\
		& Albumin           & Continuous & g/dL \\
		& Creatinine        & Continuous & mg/dL \\
		\midrule
		\multirow{2}{*}{\textit{Organ Involvement}}
		& System indicators & Binary$\times$8 & Cardiac, Respiratory, 
		Neurological, GI, Renal, 
		Metabolic, Hematological,
		Sepsis \\
		\midrule
		\textit{Outcome} & 30-day mortality & Binary & Death within 
		30 days \\
		\bottomrule
	\end{tabular}
\end{table}

%

\section{Hyperparameter configurations}\label{Appendix:Hyperparameters}

The framework-level hyperparameters are specified a priori based on the
methodological rationale of the proposed framework. The factual-prediction
filter \eqref{Eq:rmse_filter} uses $\kappa=1$, corresponding to the
within-arm mean predictor. Hence, a candidate model is excluded only when it
is outperformed by this trivial reference predictor in both treatment arms. The RATE criterion \eqref{Eq:rate} uses $\alpha(u)=1$, yielding AUTOC as
the summary measure. This choice assigns uniform weight across the targeting
operator curve and corresponds to the standard RATE summary
\cite{yadlowsky2021evaluating}. Covariate balance \eqref{Eq:smd} is assessed using standardized mean difference thresholds of $0.10$ and $0.25$. A threshold of $0.10$ is commonly used to indicate negligible residual imbalance, whereas imbalance above $0.25$ is commonly regarded as substantial, so $0.25$ serves as the more permissive gate threshold \cite{austin2009balance,rubin2001using}. For subgroup analysis, the upper and lower quartiles, $q_{75}^{(b)}$ and $q_{25}^{(b)}$ in Eq.~\eqref{Eq:subgroups}, of the predicted treatment-benefit score distribution define the high- and low-benefit subgroups, respectively. This provides a fixed ranking-based partition and is consistent with the RATE-based evaluation described in Section~\ref{sec:evaluation_metrics}. The E-value is used to assess the robustness of the estimated effect to potential unmeasured confounding \cite{vanderweele2017sensitivity}. All propensity tuning and nuisance-function fitting occur exclusively on
$\mathcal{D}_{\mathrm{tr}}$; bootstrap intervals reported throughout 
hold $\hat{\mu}_0,\hat{\mu}_1,\hat{g}$ fixed and do not propagate
nuisance-estimation uncertainty (cross-fitting is reported as a sensitivity analysis), and Phase~2 intervals are
likewise conditional on the selected model $M^*$ rather than on the full
selection-plus-estimation procedure.\\ \\ \\


The datasets were split stratified by outcome in Use case~2 and unstratified in Use case~1, whose outcome is continuous, with split seed 1983; partition and arm counts are given in Table~\ref{tab:partitions}. The bootstrap replications of the uncertainty intervals use seed 42. As a sensitivity analysis, Phase~2 is repeated with 5-fold cross-fitted AIPW on $\mathcal{D}_{\mathrm{tr}}\cup\mathcal{D}_{\mathrm{po}}$: the nuisances of each unit of $\mathcal{D}_{\mathrm{po}}$ are fitted on the folds that exclude it, and the scores are averaged over $\mathcal{D}_{\mathrm{po}}$ only. The common propensity model $\hat g$ is a Random Forest (100 trees, unweighted classes, so that its scores are not shifted towards $0.5$; their mean on $\mathcal{D}_{\mathrm{po}}$, $0.373$ and $0.389$, is close to the treatment shares, $0.367$ and $0.372$), which is tuned without outcomes: its depth is the smallest in $\{3,4,5,6,8\}$ whose 5-fold cross-validated $\mathrm{SMD}^w_{\max}$ on $\mathcal{D}_{\mathrm{tr}}$ is below $0.10$, or the most balanced otherwise; the selected depth is $6$ in Use case~1 and $8$ in Use case~2.

\begin{table}[!ht]
	\centering
	
	\caption{Partition sizes (treated/control).}
	\label{tab:partitions}
	\begin{tabular}{lccc}
		\toprule
		Use case & $\mathcal{D}_{\mathrm{tr}}$ & $\mathcal{D}_{\mathrm{ev}}$ & $\mathcal{D}_{\mathrm{po}}$ \\
		\midrule
		1 (401(k)) & 5949 (2203/3746) & 1983 (752/1231) & 1983 (727/1256) \\
		2 (RHC)    & 3441 (1320/2121) & 1147 (437/710)  & 1147 (427/720)  \\
		\bottomrule
	\end{tabular}
\end{table}

The model-specific hyperparameters are optimized separately for each model and use-case scenario. Multiple candidate configurations are evaluated by grid search using \emph{inner $5$-fold cross-validation restricted to the training partition} $\mathcal{D}_{\mathrm{tr}}$ while the tuning objective is the inner-fold policy value $\widehat{\PV}(\hat\pi_{M})$ computed within $\mathcal{D}_{\mathrm{tr}}$. The selected configurations are reported in Table~\ref{tab:model_hyperparameters}. Finally, \textsc{Causal Forest} is implemented with \texttt{CausalForestDML} of the EconML library \cite{oprescu2019econml}; as in \texttt{grf}, $\hat\mu_0=\hat m-\hat e\,\hat\tau$ and $\hat\mu_1=\hat m+(1-\hat e)\,\hat\tau$, where $\hat m$ and $\hat e$ are its cross-fitted outcome and treatment models. \textsc{DR-Learner} is implemented with \texttt{DRLearner} of the same library.

\clearpage

\begin{table}[!ht]
	\centering
	\caption{Selected model-specific hyperparameters, where UC1 and UC2 denote Use case~1 and Use case~2, respectively. Unlisted arguments retain their library defaults.}
	\label{tab:model_hyperparameters}
	\setlength{\tabcolsep}{4pt}
	\renewcommand{\arraystretch}{1.1}	
\begin{tabular}{llL{9cm}}
	\toprule
	Use case & Model     & Hyperparameters \\
	\midrule
	UC1 & S-LR      & -- \\
	UC1 & T-LR      & -- \\
	UC1 &  S-NN     & $n_{\mathrm{neighbors}}=30$,
	$\mathrm{metric}=\ell_1$ \\
	UC1 & S-RF  & $n_{\mathrm{estimators}}=150$,
	$\mathrm{max\_depth}=6$,
	$\mathrm{min\_samples\_split}=4$ \\
	UC1 & S-GBM     & $n_{\mathrm{estimators}}=100$,
	$\mathrm{max\_depth}=5$,
	$\mathrm{learning\_rate}=0.1$ \\
	UC1 & Dragonnet & targeted regularization (loss ratio $1$), batch size $16$, $10\%$ validation split, Adam ($lr=10^{-3}$, at most 100 epochs) + SGD ($lr=10^{-5}$, momentum $0.9$, at most 300 epochs), with early stopping \\
	UC1 & C-XGBoost & $n_{\mathrm{estimators}}=200$,
	$\mathrm{max\_depth}=3$,
	$\mathrm{min\_child\_weight}=2$,
	$\mathrm{max\_leaves}=8$,
	$\mathrm{learning\_rate}=0.05$,
	$\mathrm{tree\_method}=\mathrm{hist}$ \\
	UC1 & C-XGBoost (treg) & $n_{\mathrm{estimators}}=100$,
	$\mathrm{max\_depth}=3$,
	$\mathrm{min\_child\_weight}=1$,
	$\mathrm{max\_leaves}=8$,
	$\mathrm{learning\_rate}=0.05$,
	$\mathrm{reg\_alpha}=1.0$,
	$\mathrm{tree\_method}=\mathrm{hist}$,
	$\epsilon=0.001$ \\
		UC1 & Causal Forest & $n_{\mathrm{estimators}}{=100}$, $\mathrm{max\_depth}=10$, $\mathrm{min\_samples\_leaf}=20$, $\mathrm{min\_samples\_split}=10$, $\mathrm{max\_samples}=0.45$, honest splitting, 2-fold cross-fitted nuisances (random forest or Lasso, selected by cross-validation), $\mathrm{random\_state}=42$ \\
		UC1 & DR-Learner & outcome model: gradient boosting (100 trees, $\mathrm{max\_depth}=3$, $\mathrm{learning\_rate}=0.1$); propensity model: random forest or cross-validated logistic regression, selected by cross-validation; 2-fold cross-fitting; linear final stage; $\mathrm{min\_propensity}=0.01$, $\mathrm{random\_state}=42$ \\
		\midrule
		UC2 & S-LR      & -- \\
		UC2 & T-LR      & -- \\
		UC2 & S-RF  & $n_{\mathrm{estimators}}=150$,
		$\mathrm{max\_depth}=6$,
		$\mathrm{min\_samples\_split}=4$ \\
		UC2 & S-NN     & $n_{\mathrm{neighbors}}=7$,
		$\mathrm{metric}=\ell_2$ \\
		UC2 & S-GBM     & $n_{\mathrm{estimators}}=200$,
		$\mathrm{max\_depth}=5$,
		$\mathrm{learning\_rate}=0.05$ \\
		UC2      & Dragonnet & targeted regularization (loss ratio $1$), batch size $16$, $10\%$ validation split, Adam ($lr=10^{-3}$, at most 100 epochs) + SGD ($lr=10^{-5}$, momentum $0.9$, at most 300 epochs), with early stopping \\
		UC2 & C-XGBoost & $n_{\mathrm{estimators}}=200$,
		$\mathrm{max\_depth}=4$,
		$\mathrm{min\_child\_weight}=2$,
		$\mathrm{max\_leaves}=4$,
		$\mathrm{learning\_rate}=0.1$,
		$\mathrm{tree\_method}=\mathrm{hist}$ \\
		UC2 & C-XGBoost (treg) & $n_{\mathrm{estimators}}=150$,
		$\mathrm{max\_depth}=5$,
		$\mathrm{min\_child\_weight}=1$,
		$\mathrm{max\_leaves}=4$,
		$\mathrm{learning\_rate}=0.05$,
		$\mathrm{reg\_alpha}=3.0$,
		$\mathrm{tree\_method}=\mathrm{hist}$,
		$\epsilon=0.001$ \\
		UC2 & Causal Forest & $n_{\mathrm{estimators}}{=100}$, $\mathrm{min\_samples\_leaf}=5$, $\mathrm{min\_samples\_split}=10$, $\mathrm{max\_samples}=0.45$, honest splitting, 2-fold cross-fitted nuisances (random forest or Lasso, selected by cross-validation), $\mathrm{random\_state}=42$ \\
		UC2 & DR-Learner & outcome and propensity models: random forest or cross-validated linear/logistic regression, selected by cross-validation; 2-fold cross-fitting; linear final stage; $\mathrm{min\_propensity}=10^{-6}$, $\mathrm{random\_state}=42$ \\
		\bottomrule
	\end{tabular}	
\end{table}

\clearpage

\section{Weight diagnostics}\label{app:weights}

\begin{figure}[!ht]
	\centering
	\begin{minipage}[t]{0.48\textwidth}
		\vspace{0pt}\centering
		\includegraphics[width=\textwidth]{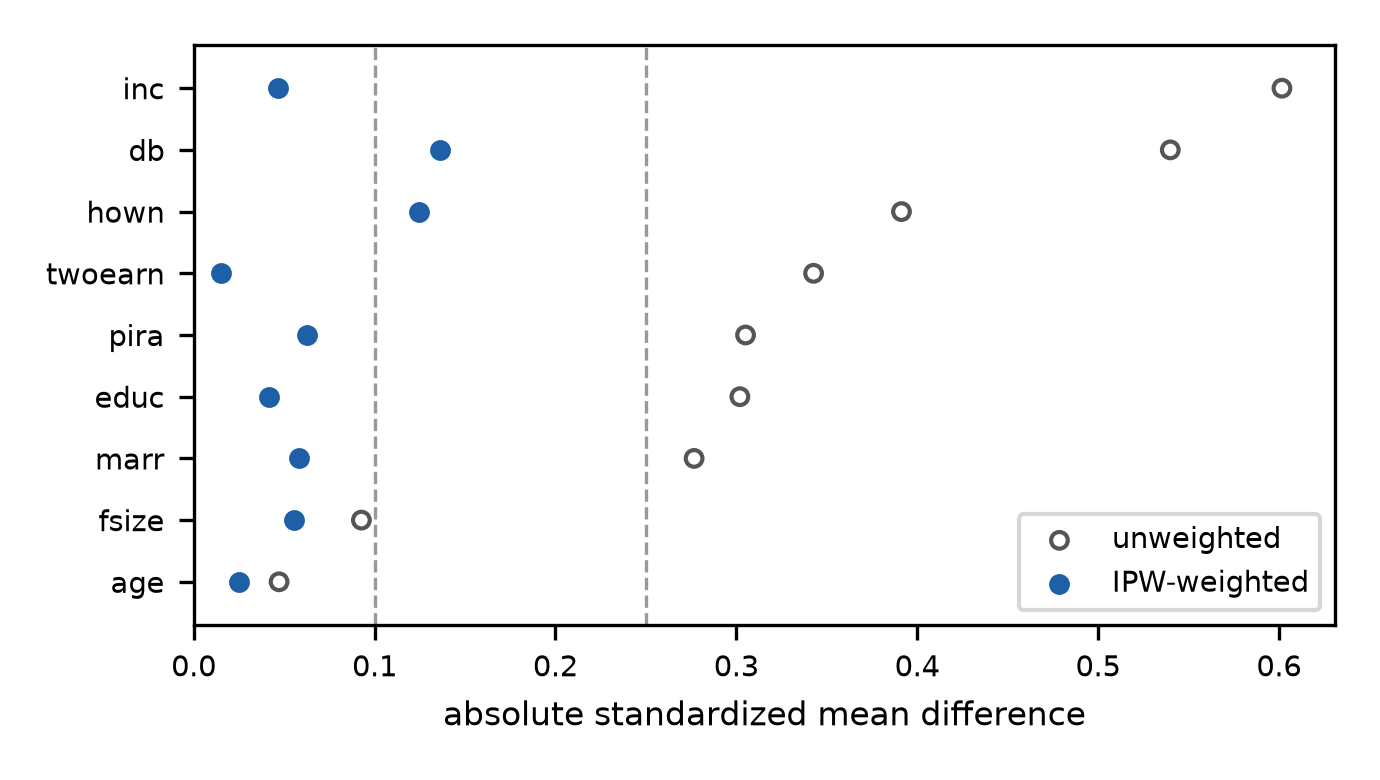}\\
		\small (\textbf{a}) Use case~1
	\end{minipage}\hfill
	\begin{minipage}[t]{0.48\textwidth}
		\vspace{0pt}\centering
		\includegraphics[width=\textwidth]{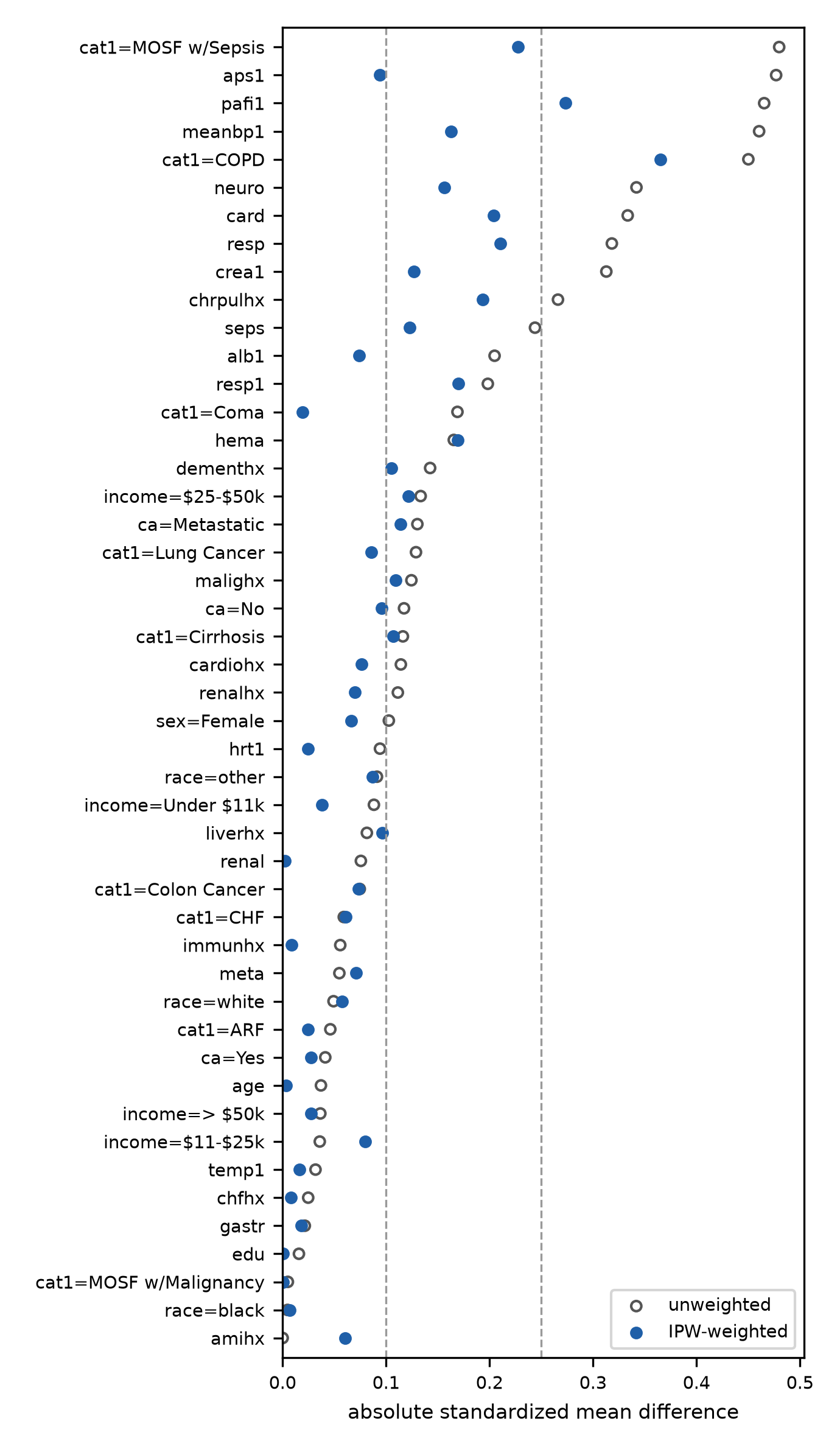}\\
		\small (\textbf{b}) Use case~2
	\end{minipage}
	\caption{Love plots on $\mathcal{D}_{\mathrm{po}}$: absolute standardized mean difference of each covariate before (open circles) and after (filled circles) IPW weighting with the common $\hat g$. Dashed lines mark $\lambda_0=0.10$ and $\lambda=0.25$.}
	\label{fig:love}
\end{figure}

Table~\ref{tab:weights} summarizes the inverse-propensity weights on the policy partition $\mathcal{D}_{\mathrm{po}}$, computed with the common $\hat g$ of Section~\ref{sec:experiments} and the clipping of Algorithm~\ref{alg:llm_pipeline}: the ATE weights by arm, and the weights of the units whose observed treatment agrees with the induced policy $\hat\pi_{M^*}$ (concordant units), which are the only units entering the IPW policy value. Figure~\ref{fig:love} shows the absolute standardized mean difference of every covariate on $\mathcal{D}_{\mathrm{po}}$ before and after IPW weighting (Love plots); nominal covariates are expanded into one indicator per level, and only one indicator of each two-level covariate is shown, since both have the same absolute difference.

\clearpage

\begin{table}[!ht]
	\centering
	\caption{Inverse-propensity weights on $\mathcal{D}_{\mathrm{po}}$: number of units ($n$), effective sample size (ESS), and minimum, median and maximum weight.}
	\label{tab:weights}
	\setlength{\tabcolsep}{4pt}
	
	\begin{tabular}{llccccc}
		\toprule
		Use case & Weights & $n$ & ESS & Min & Median & Max \\
		\midrule
		UC1 & ATE, treated              & 727  & 551  & 1.28 & 2.08 & 12.05 \\
		& ATE, control              & 1256 & 1140 & 1.04 & 1.40 & 4.19 \\
		& Policy value, concordant  & 733  & 554  & 1.15 & 2.08 & 12.05 \\
		& Discordant units          & 1250 & --   & --   & --   & --   \\
		\midrule
		UC2 & ATE, treated              & 427  & 361  & 1.27 & 2.01 & 9.83 \\
		& ATE, control              & 720  & 669  & 1.07 & 1.47 & 4.34 \\
		& Policy value, concordant  & 625  & 520  & 1.11 & 1.57 & 9.83 \\
		& Discordant units          & 522  & --   & --   & --   & --   \\
		\bottomrule
	\end{tabular}
\end{table}

\vfill \

\end{document}